\documentclass[journal=tches,manuscript]{iacrtrans}

\usepackage{color}
\usepackage{graphicx}
\usepackage{tikz}
\usetikzlibrary{positioning, shapes, arrows.meta, fit, backgrounds}
\usepackage{booktabs}
\usepackage{subcaption}
\newcommand*\circled[1]{\tikz[baseline=(char.base)]{\node[shape=circle,fill,inner sep=1pt] (char) {\textcolor{white}{#1}};}}

\usepackage{amsmath,amssymb,amsfonts}
\usepackage{hyperref}

\usepackage{balance}
\usepackage{booktabs}
\usepackage{algorithmic}
\usepackage{xcolor}
\usepackage{textcomp}
\usepackage[inline]{enumitem}
\usepackage[linesnumbered,ruled,vlined]{algorithm2e}
\SetKwInput{KwInput}{Input}
\SetKwInput{KwOutput}{Output}
\SetKwProg{Init}{Initialize}{}{}
\SetKwComment{Comment}{$\triangleright$\ }{}
\usepackage{multicol}
\usepackage{multirow}
\usepackage{todonotes}
\AtBeginDocument{%
  }

\author{
Tishya Sarma Sarkar\inst{1}
\and
Shivam Choudhury\inst{1}
\and
Abhishek Chakraborty\inst{1}
\and
Sarani Bhattacharya\inst{1}
\and
Marc Stöttinger\inst{2}
\and
Steffen Reith\inst{2}
\and \\
Debdeep Mukhopadhyay\inst{1}
}

\institute{
Indian Institute of Technology, Kharagpur, India\\
\email{tishyasarmasarkar@gmail.com},
\email{pran8sh@gmail.com},
\email{achakraborty280@gmail.com},
\email{bhattacharya.sarani.iitkgp@gmail.com},
\email{debdeep.mukhopadhyay@gmail.com}
\and
RheinMain University of Applied Sciences, Wiesbaden, Germany\\
\email{Marc.Stoettinger@hs-rm.de},
\email{Steffen.Reith@hs-rm.de}
}

\title[Any CLUE Where’s WALDO?]{Any CLUE Where’s WALDO?: Golden Circuit-Free Standard Cell Localization and Classification from Noisy IC SEM Images}

\begin{document}

\maketitle

\keywords{Hardware Assurance, Hardware Reverse Engineering, Process Design Kit (PDK), Graphic Data System II (GDSII), Automatic Image Annotation (AIA)}

\begin{abstract}
  In recent years, Electronic Design Automation (EDA) has streamlined all fabrication stages using proprietary tools, with fabless enterprises outsourcing Integrated Circuit (IC) designs to external foundries, which introduces an avalanche of security risks such as the inclusion of malicious alterations in the design logic, Intellectual Property (IP) infringement and piracy, hardware Trojan insertion, IC overproduction, counterfeit ICs, and reverse engineering of the original functionality.
  Furthermore, detecting such malicious modifications in fabricated ICs using state-of-the-art hardware reverse engineering (HRE) tools demands significant domain expertise, as most modifications remain dormant or structurally stealthy to evade detection. The handful of existing HRE tools are mostly dependent on manually annotated images, which leads us back to the persistent challenge of domain-specific knowledge and time-consuming database generation. \textcolor{black}{Moreover, conventional detection techniques that involve image-based probing of fabricated ICs, such as Scanning Electron Microscopy (SEM)-based imaging, further dictate the availability of a golden Graphic Data Systems (GDSII) file of the original design. }
  In this paper, we propose \textcolor{black}{an end-to-end pipeline, \textbf{CLUE} \textit{for} \textbf{WALDO} that leverages extant attributes derived from SEM images of fabricated ICs for localizing and inferring the underlying standard cell map, completely independent of baseline circuit schematics, such as GDSII or high-level functional details. Our proposed systematic localization and classification methodology first confines the repetitive power rails in target SEM images, which reduces the search map to a set of bounded row strips. To further localize standard cells nested within the row strips, we utlize a combination of zero-shot inference and a classical heuristic-based segmentation mask quality assessment mechanism. Finally, the pipeline generates a standard cell map per SEM image and the corresponding GDSII equivalent image tile. At its core, our pipeline aims to unravel the underlying standard cell distribution of target fabricated ICs without relying on a golden GDSII file as a reference baseline.} As a proof of concept, we demonstrate the credibility of our proposed pipeline on SEM images of three actual ICs designed using the \textbf{IHP} \textbf{130nm} and \textbf{SkyWater} \textbf{130nm} open-source PDKs. \textcolor{black}{Additionally, we demonstrate the generalizability of our power rail segmentation and standard cell localization algorithms by leveraging SEM images of four other process technology nodes: \textbf{28\ nm}, \textbf{40nm}, \textbf{65nm}, and \textbf{90nm}, respectively. 
  We achieve a \textbf{micro F1-score} of \textbf{$0.97$} in correctly localizing the power rails and a \textbf{macro predicted IoU} of \textbf{$0.923$} in further localizing the cells nested within the SEM images. Without manually labelled training data, ConvNeXt-Base achieves 80.0\% \textbf{top-1 accuracy} (95\% CI: 75.2--83.7\%), 80.1\% balanced accuracy, and a \textbf{macro-F1} score of 0.802 for localized-cell classification, while achieving 0.839 \textbf{AP50}, 0.813 \textbf{mean IoU}, 0.687 \textbf{precision}, 0.953 \textbf{recall}, and 0.798 \textbf{F1-score} for cell localization against IHP-130nm ground-truth bounding boxes, demonstrating its effectiveness in both standard-cell recognition and localization.}
  To the best of our knowledge, this is the first work in published literature that attempts to localize, classify, and infer the logic cell map of an IC directly from noisy SEM images without a priori knowledge of the golden circuit.
\end{abstract}

\section{Introduction}    \label{sec:intro}

Integrated Circuits (ICs) are the foundational technology of today's interconnected digital world, with applications spanning all major sectors- from entertainment to healthcare. The power of these ICs stems from their high transistor density, which is millions of microscopic switches that handle the complex functionality and computations required by modern electronics. Contemporary Process Design Kits (PDKs) include a variety of standard cells, which are different combinations of multiple transistors tailored for specific logical operations. The variation in transistor combinations makes the appearance of standard cells unique in its own way. The unique structure of individual standard cells is a result of the stacked organization of different layers, such as the active substrate, polysilicon, contact, and metal layer, respectively. This structural variation is responsible for the functional disparity between the different standard cells, such as an XOR and an OR gate. However, such structural and functional disparity creates a loophole that allows the identification of different standard cells in IC layouts. This scenario opens the door to possible plagiarism and other malicious activities, facilitated by state-of-the-art imaging technologies, such as Scanning Electron Microscopes (SEMs), Transmission Electron Microscopes (TEMs), and Focused Ion Beam (FIB). Moreover, open-source PDKs, such as SkyWater $130\,nm$ PDK~\cite{skywater_open_source_pdk}, IHP $130\,nm$ PDK~\cite{IHP-Open-PDK}, \cite{ihp_paper}, NanGate $45\,nm$ PDK~\cite{Nangate45}, freePDK $45\,nm$ PDK~\cite{FreePDK45}  and IC fabrication flows, such as OpenLane~\cite{OpenLane}, have drastically eased the journey from Register Transfer Level (RTL) to Graphic Data Systems (GDSII), especially for fabless semiconductor companies. However, these accessible technologies have further paralyzed the electronic supply chain.

Hardware Reverse Engineering (HRE) poses as two sides of a coin. On one side, it enables a hardware designer to verify that the fabricated IC complies with their original design. On the other side, it provides a route for adversaries to snoop into the IC design \cite{survey_ic_re}, \cite{hardware_reverse_engineering}, \cite{counterfeit_ic}. 
There are a handful of contemporary HRE tools, encompassing academic ventures as well as industrial initiatives \cite{survey_ic_re}, \cite{hre_survey}. Amongst them, the most notable tools are CircuitVision by TechInsights, ChipJuice by Texplained \cite{chipjuice_texplained}, Pix2Net by MITRE \cite{pix2net_manual}, Hardware Analyzer (HAL) \cite{hal}, and DeGate \cite{Degate}. While CircuitVision, ChipJuice, and Pix2Net are industrial pursuits and heavily commercialized, HAL and DeGate are academic frameworks.  Nonetheless, these handful of HRE tools have only been able to touch the boundary of netlist extraction, which is the first phase of HRE. 
Several works propose and evaluate Computer Vision (CV) and Machine Learning (ML) approaches, such as GNN-RE \cite{gnn-re}, and \cite{dana} structural/ functional analyses, for the challenging phase of specification discovery from gate-level netlists. 
Other works detail frameworks like EDA-Schema \cite{eda-schema} for organizing digital design data and Genesis \cite{Genesis} or ReGDS \cite{ReGDS} for extracting gate-level netlists from GDSII files by using techniques like subgraph isomorphism for pattern matching, aiming for high efficiency in both HRE and design verification. Nonetheless, most of these works presume the availability of a golden circuit or even a reconstructed netlist.

Imaging-based HRE tools largely depend on manually labeled representative datasets, which adversely increases the required domain-level expertise. The unavailability of ample standard cell layout datasets makes it more difficult for hardware IP designers to determine the authenticity of their designs using the HRE tools. Amongst such tools, \cite{SEM2GDS} deserves a special mention. 
They propose a method to transform the SEM images into GDSII equivalent images by systematically targeting the process variations, inherent noise in the SEM image, and the tapered corners and edges that arise due to fabrication. 
In this regard, Automatic Image Annotation (AIA) based techniques are worth mentioning. AIA, also called image tagging, is a CV process where a system automatically assigns descriptive metadata, like keywords or captions, to a digital image. 
There are different methods by which AIA can be achieved, including Convolutional Neural Network (CNN)- based AIA, Recurrent Neural Network (RNN)-based AIA, Deep Neural Networks (DNN)-based AIA, Long-Short-Term Memory (LSTM)-based AIA, and Stacked auto-encoder (SAE)-based AIA \cite{aia_review}, \cite{aia_deep_cnn}, \cite{aia_cross_media_relevance}. 

In this work, we unearth an AIA methodology to \textcolor{black}{localize and classify standard cells in a target IC by incorporating state-of-the-art CV algorithms for noisy SEM images. We propose a unified pipeline that leverages image-based cues and geometrical attributes of the target SEM layout images for localization and segmentation of standard cells contained in those SEM images. \textit{The main enabling notion of our proposed tool is \circled{1} the automated localization of power rails, which are repetitive and visually distinct structures in IC SEM images, using a novel layer-agnostic power-rail segmentation algorithm and then on a granular level \circled{2} discovering the underlying standard cells, which are diffused within the localized power rail rows.} 
We call this tool \textit{\textbf{C}ircuit \textbf{L}ayout \textbf{U}nderstanding \textbf{E}ngine} \textbf{(CLUE)} \textit{for} \textit{\textbf{W}eakly supervised \textbf{A}utomated \textbf{L}ayout \textbf{D}etection and \textbf{O}bject recognition} \textbf{(WALDO)}, CLUE \textit{for} WALDO. The power rail localization step equips the tool with "the clues" in the layouts, thus reducing the search space for the standard cell discovery. Subsequently, granular instance segmentation localizes standard cells across the row strips, addressing a dense spatial retrieval problem akin to the classic 'Where's Waldo?' search challenge.}


Unlike prevalent tools that utilize supervised learning models by providing manually labeled clean datasets \cite{swint_gan}, \cite{patch_based_adv_seg}, CLUE \textit{for} WALDO harnesses the method of automatic row segmentation and weak supervision-based instance segmentation by generating pseudo-labels or templates of the standard cell structures directly from the PDK of the design under test. 
This feature will provide hardware reverse engineers with the flexibility to test different IC designs, fabricated using different PDKs. The user does not need any prior knowledge of the underlying GDSII, which is a common requirement in most of the contemporary HRE tools. Additionally, they do not need to provide a large dataset of manually annotated or labeled SEM patches for the tool to learn the structures. With this work, we intend to enhance the significance of HRE tools for auditing fabricated ICs and defending against hardware tampering, IP theft, and hardware Trojan insertion. The inferred standard cell map provides a structural representation that supports subsequent hardware assurance analysis, including discrepancy investigation and potential Trojan localization, when combined with appropriate reference information or validated anomaly-detection criteria.

\subsection{Contributions}   \label{contribution}
Our contributions are enumerated as follows:
\textcolor{black}{
\begin{enumerate}
    \item We propose a unified, annotation-free, and hierarchical localization framework for recovering the standard cell organization of fabricated ICs from noisy SEM images. The proposed framework combines two complementary workflows, \textbf{CLUE} and \textbf{WALDO}, unified as a single pipeline, to progress from raw SEM imagery to a granular standard cell map and the corresponding power rail structure, without requiring the GDSII of the target IC or manually annotated SEM training data. The framework assumes access to the underlying PDK and its standard cell library, which can be obtained using standard operating procedures, agnostic of the designer.
    \item We introduce our centerpiece \textbf{CLUE}, a layer-agnostic power-rail localization and segmentation method that identifies the periodic organization of standard cell rows from SEM images.
    CLUE exploits complementary image cues, including horizontal uniformity and brightness occupancy to detect the periodic row structure across different process technologies and imaged layers. This enables robust localization even when power rails are discontinuous, contact-sparse, or primarily characterized by thin horizontally uniform structures.
    \item Subsequently, we introduce \textbf{WALDO}, a granular standard cell localization and segmentation workflow that leverages the class-agnostic instance segmentation capability of Segment Anything Model (SAM) \cite{sam}. Rather than requiring manually annotated SEM masks for every standard cell, WALDO utilizes the row structure identified by CLUE to constrain the search space and obtains candidate cell instances directly from the SEM image. This enables fine-grained localization and segmentation of individual standard cells in the absence of ground-truth SEM annotations.
    \item We propose a novel \textbf{$SegmentRectifier()$} mechanism to sanitize and refine the population of candidate instances generated by SAM. Since the generic SAM model produces heterogeneous and potentially irrelevant segments when applied directly to noisy SEM imagery, $SegmentRectifier()$ evaluates each candidate using geometry-aware criteria derived directly from its segmentation mask to retain physically meaningful standard cell instances while suppressing spurious and fragmented segments. 
    \item We develop a \textbf{standard cell identification and mapping stage} that associates the segmented SEM instances with the corresponding cells in the available standard cell library. The resulting output is a \textbf{standard cell map} of the SEM patch, providing the location and identity of individual standard cells without requiring access to the particular GDSII layout of the chip. 
    \item We further recover the \textbf{VDD/VSS power-rail structure} from the periodic row organization identified by CLUE and integrate it with the inferred standard cell map. This produces a higher-level physical representation containing both the placement of individual standard cells and their corresponding power rail organization. 
    \item We validate the credibility and generalizability of the proposed CLUE \textit{for} WALDO pipeline on both public and proprietary SEM datasets across varied layouts and imaging conditions. Our experimental results on six ICs fabricated in $28\text{ nm}$, $40\text{ nm}$, $65\text{ nm}$, $90\text{ nm}$, and $130\text{ nm}$ process nodes confirm its efficiency.
\end{enumerate}}



\textbf{Organization:}
The rest of the paper is organized as follows: We discuss the motivation and threat model in Section~\ref{sec:motivation}. In Section~\ref{sec:clue_for_waldo} we propose our tool, CLUE \textit{for} WALDO, which segments and identifies the power rails and standard cells from raw SEM image patches in a weakly-supervised setting. 
We validate our proposed framework in Section~\ref{sec:results}. 
Finally, we conclude in Section~\ref{sec:conclusion}, along with a brief discussion on the ethical roadmap, prospect and future scope of this specific domain in the hardware security paradigm in Section~\ref{subsec:discussion} and Section~\ref{subsec:futurescope}.

\section{Motivation}     \label{sec:motivation}

The steady growth of IP piracy and hardware design infringement mandates the availability of authentication tools that can validate the authenticity of target ICs. Such authentication tools should be robust against noisy environments, such as SEM images and fabrication features, while also capable of detecting any modifications made to the original design. Moreover, HRE tools require expensive manual annotation and labeling, which is infeasible in the case of IC layouts, where millions of standard cells are connected via complex circuitry. Furthermore, the inculcation of the fabless IC design ecosystem and the adoption of open-source PDKs and IC fabrication flows invite unsolicited surveillance of the design under test (DUT), thus necessitating a way of democratizing state-of-the-art HRE tools for cross-verification. The establishment of IC camouflaging techniques is still vulnerable and depends on various fabrication restrictions. Thus, a streamlined process to handle this bottleneck is to adopt a method to automatically segment and classify the individual standard cell polygons from noisy IC SEM images.

\begin{figure*}[t]
\centering
\includegraphics[width=0.90\textwidth]{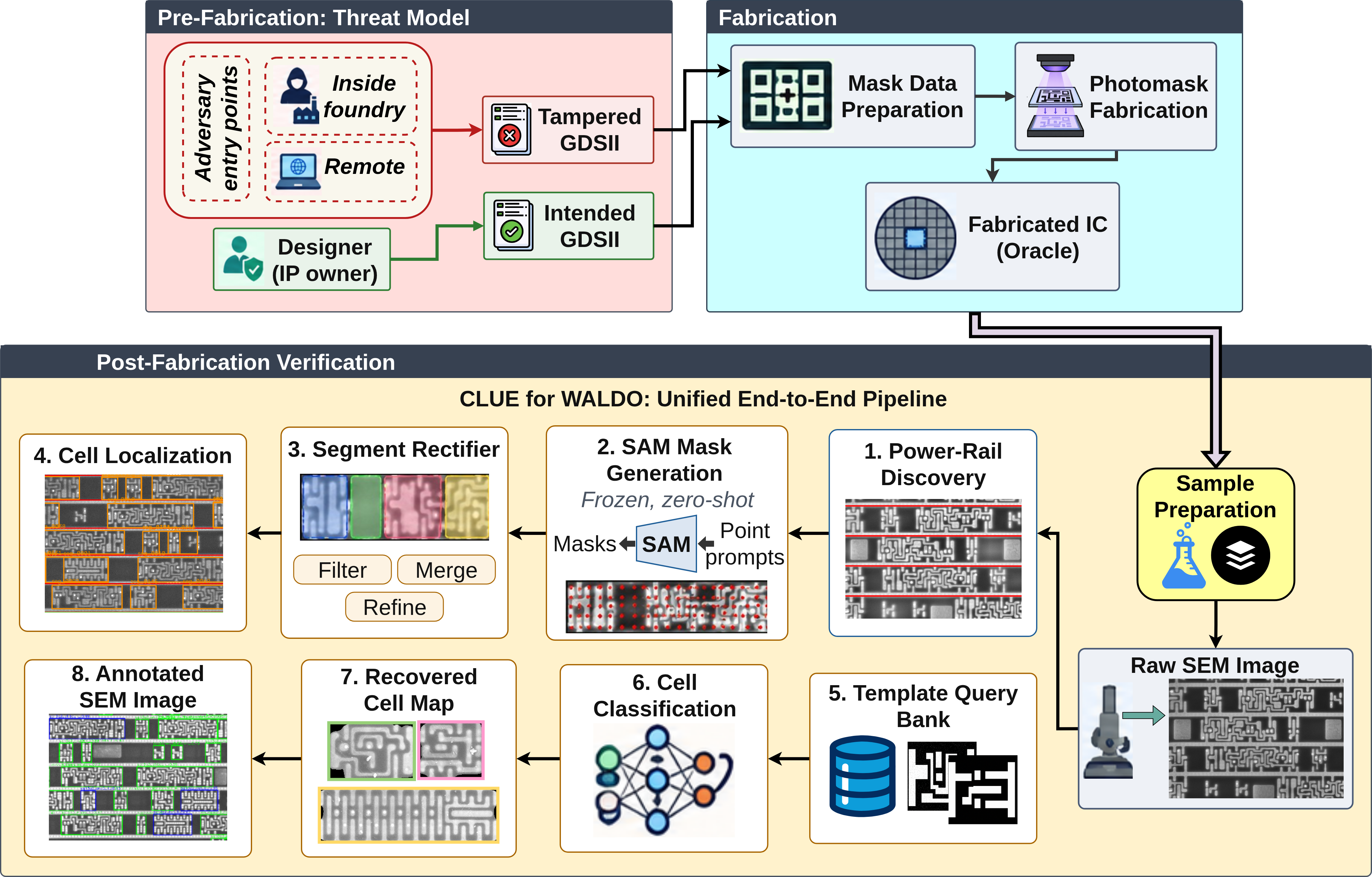}
\caption{Overview of the proposed pipeline for automated standard cell detection and classification from SEM images.}
\label{fig:pipeline}
\end{figure*}

\subsection{Threat Model} \label{subsec:threat_model}

\textcolor{black}{
We consider two primary adversarial entry points: 
\textcircled{a} an inside-foundry attacker and 
\textcircled{b} an outside-foundry or supply-chain attacker. 
The two settings differ primarily in their access to the original design 
artifacts. An inside-foundry attacker may have access to the golden design 
$\mathcal{G}$, including the target-chip GDSII and netlist, as well as the 
corresponding standard cell library $\mathcal{L}_{PDK}$. An outside-foundry 
attacker does not necessarily possess $\mathcal{G}$ and may instead have 
access to the fabricated IC $\mathcal{O}_{IC}$, its observable functional 
behavior, and the standard cell library when the underlying PDK is publicly 
available or otherwise accessible. We do not assume that either attacker 
necessarily has access to manually annotated SEM images. The premise of the threat model is depicted in Figure~\ref{fig:pipeline}.}

\textbf{Adversarial Model:}
\textcolor{black}{The adversary may maliciously modify the design or fabricated device by 
altering a subset of standard cell instances. In particular, an original 
cell $c_i$ may be replaced by a functionally different cell $c_j$ that has 
similar physical characteristics, or additional logic may be introduced to 
implement a hardware Trojan. The adversary aims to preserve basic 
manufacturability constraints, 
and to minimize the 
probability of detection through conventional functional testing. The 
adversary may also possess knowledge of, or experimentally probe, the 
imaging-based verification process $\mathcal{V}$.}

\textcolor{black}{The primary objective of the proposed HRE system is therefore to recover the 
standard cell organization of the fabricated device from SEM imagery, thereby identifying discrepancies that may indicate malicious modification. \textbf{Importantly, 
the proposed system does not assume access to the target chip's golden GDSII 
or manually annotated SEM data during inference.} It does, however, leverage 
the underlying PDK and standard-cell library, including the physical cell 
templates required for cell identification. Thus, the proposed setting is 
more accurately characterized as \emph{PDK-assisted HRE without target-chip GDSII or manual SEM annotation}.}

\textcolor{black}{The adversarial objective can be expressed as making a modified cell 
$c_j$ visually confusable with its original counterpart $c_i$ under the 
available imaging process:
\begin{equation}
\Pr_{x \sim \mathrm{imaging}(c_i)}
[\mathcal{V}(x)=i]
\approx
\Pr_{x \sim \mathrm{imaging}(c_j)}
[\mathcal{V}(x)=i].
\label{eq:prob_ci_cj}
\end{equation}
Under this threat model, the attacker seeks to reduce the physical 
separability between legitimate and modified structures while maintaining 
functional stealth. The proposed methodology addresses this threat by 
recovering the underlying standard cell map directly from fabricated device 
imagery rather than relying exclusively on functional behavior or comparison 
with the target-chip GDSII.}

\textbf{System Model:}
\label{subsubsec:system_model}
\textcolor{black}{
Let $\mathcal{G}$ denote the golden design of the target IC, 
$\mathcal{L}_{PDK}$ the available PDK standard cell library, 
$\mathcal{O}_{IC}$ the fabricated IC, and $\mathcal{C}$ the set of 
standard cell instances present in the fabricated device. The proposed 
system assumes access to $\mathcal{L}_{PDK}$ and SEM observations of 
$\mathcal{O}_{IC}$, but does not require the target-chip GDSII contained in 
$\mathcal{G}$ or manually annotated SEM images during inference. The information assumptions used throughout this work are summarized as follows:
    \textcircled{a} \textbf{Target-chip GDSII:} The golden GDSII is not provided as an 
    input to the proposed HRE pipeline.
    \textcircled{b} \textbf{PDK access:} The underlying PDK and its standard cell 
    library are assumed to be accessible. This information provides the 
    candidate cell identities and their physical/layout templates, thus making our approach design-agnostic.
    \textcircled{c} \textbf{Manually labeled SEM data:} No manually annotated SEM 
    dataset is required for training the proposed standard cell 
    localization pipeline. }

\section{CLUE \textit{for} WALDO: The Framework}      \label{sec:clue_for_waldo}

\subsection{Methodology} \label{methods}
The first stage of our tool identifies consistent structural features in image patches to serve as anchors for our proposed HRE tool. In circuit layouts, the power rails appear across consistent intervals, which provides a repeated pattern in the layout. Hence, CLUE preliminarily identifies the power rails in the SEM patches and uses them to segment the rows. 
It ingests raw SEM images and produces a complete power rail map. \textcolor{black}{In essence, this tool localizes the power rails in SEM images and generates a set of row strips of consistent dimensions, thus providing the literal "clue" to further localize standard cells that are distributed in each of these row strips. CLUE identifies the invariant periodic organization of standard-cell rows using independently validated image cues, making the localization mechanism substantially less dependent on the physical appearance of the imaged layer.}

Moreover, the notion behind WALDO is based on the renowned hidden-object game "\textit{Where's Waldo?}", where players search for Waldo in crowded, intricate illustrations. Within the context of our framework, "Waldo" designates the entire set of standard cells within the circuit layout, rather than a singular instance. Our proposed framework, WALDO, performs instance segmentation and detection, which allows it to identify multiple instances of the individual cells in the SEM patches. 
The process comprises a series of searching and matching events, similar to the game \textit{"Where's Waldo?"}. The model learns the template structure of individual standard cells from a PDK-derived per-cell dataset and then searches for those particular polygons in the SEM patches iteratively. \textit{The domain shift between the standalone PDK reference masks or templates and the SEM derived segments is what makes our approach weakly supervised and novel at the same time, as this method does not provide the model with obvious SEM derived manual annotations as training data, but instead provides a clean slate of ideal geometric polygons with sharp edges and corners}. Once a particular polygon is identified, it is classified based on the label of the predicted original cell.   




\begin{algorithm}
\caption{Template Query Bank Generation}
\label{alg:bank_generation}
\footnotesize{
\KwInput{Target PDK $\mathcal{L_{PDK}}$}
\KwOutput{Template Query Bank $\mathcal{Q_B}$}


    
    
\ForEach{cell $c_i \in \mathcal{L}_{PDK}$}{
    \Comment{Extract M1, CNT, Poly, ACT polygons $\{\mathcal{P}_{c_i}\}$}
    \Comment {Rasterize polygons:}
    $\mathcal{T_R} \leftarrow \text{Rasterize}(\mathcal{P}_{c_i}) \ \forall c_i \in \mathcal{L}_{PDK}$\;
    \Comment{Assign label $y_i \leftarrow \text{cell\_name}(c_i)$}
    \Comment {Apply augmentation $Aug(\cdot)$:}
    $\{\mathcal{T_R}^{(k)}\}_{k=1}^{K} = Aug(\mathcal{T_R})$\;
    \Comment {Add to query bank:}
    $\mathcal{Q_B} \leftarrow \mathcal{Q_B} \cup \{(\mathcal{T_R}^{(k)}, y_i)\}$\;
}
\Return{$\mathcal{Q_B}$}\;
}
\end{algorithm}

\subsection{\textbf{Stage 1: Template Query Bank Generation}} \label{subsec:query_bank}

The process of generating $\mathcal{Q_B}$ is summarized in Algorithm~\ref{alg:bank_generation}. 
As mentioned, WALDO is a weakly-supervised algorithm that depends on pseudo-labels derived from the PDK. It can also be built using the target PDK, which contains the liberty files for every standard cell member. These pseudo-labels are composed of the polygonal structures of the standard cells, including the active substrate layers, polysilicon, contact, and metal 1 layers, respectively. The standard cell templates are rasterized from their corresponding vector-based graphics into a raster format, as explained in line 2 of Algorithm~\ref{alg:bank_generation}. 

\begin{figure}[h]
    \centering
    \begin{subfigure}{0.24\textwidth}
    \centering
        \includegraphics[width=\textwidth]{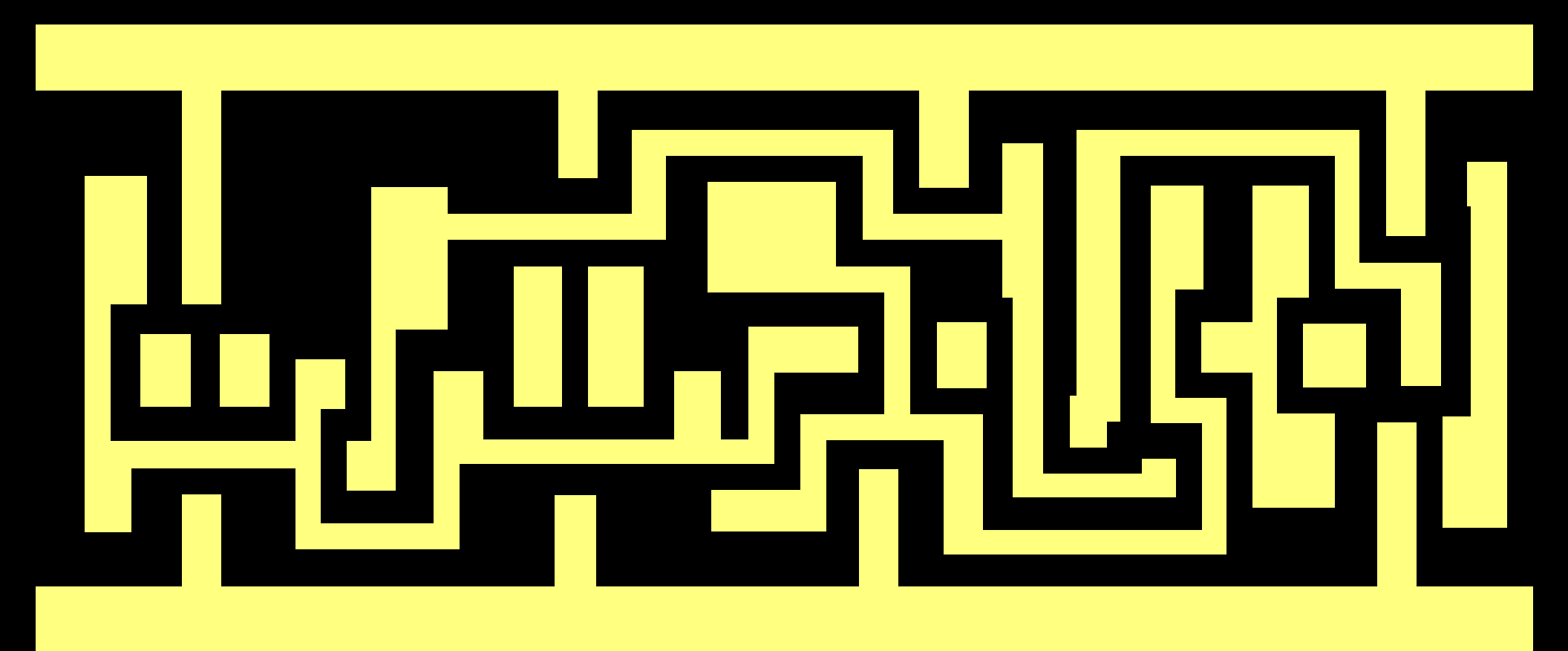}
        \caption{}
        \label{fig:mux4_1_metal}
    \end{subfigure}
    \begin{subfigure}{0.24\textwidth}
    \centering
        \includegraphics[width=\textwidth]{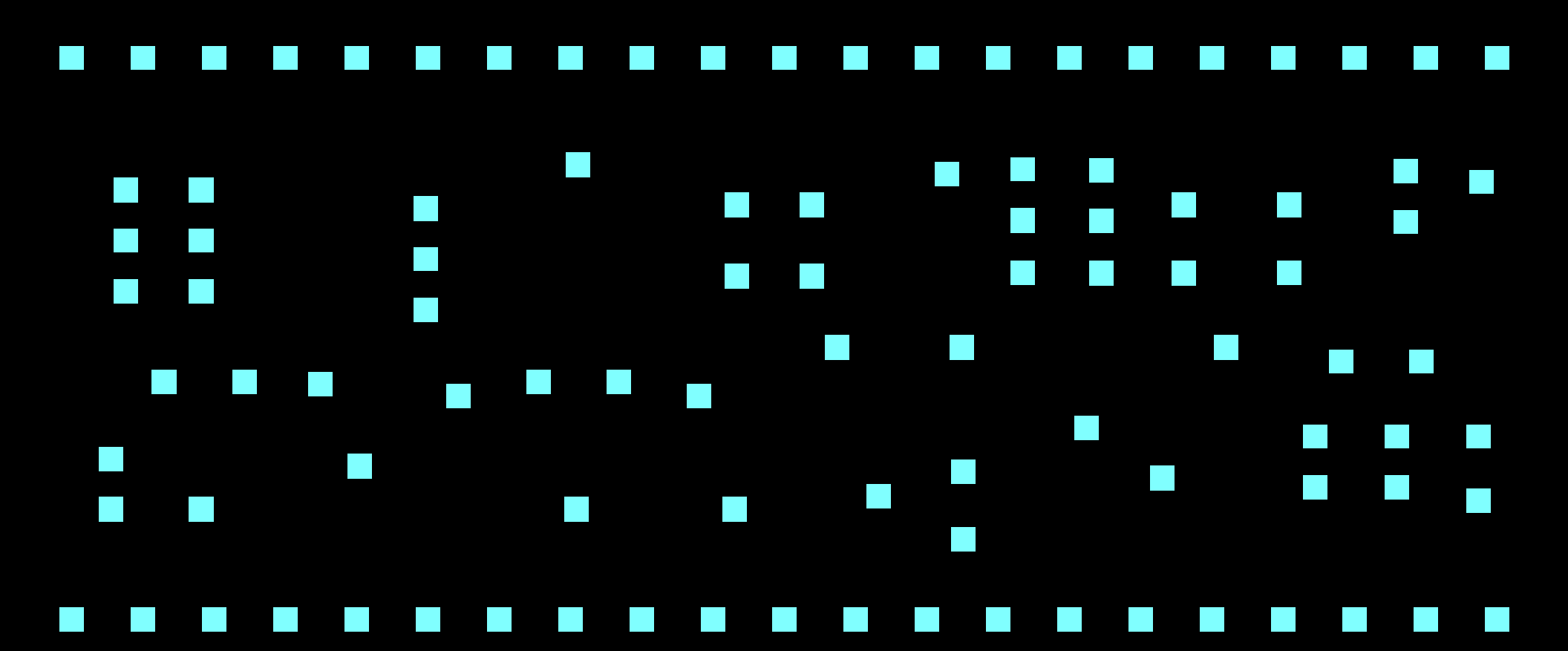}
        \caption{}
        \label{fig:mux4_1_contact}
    \end{subfigure}
    \begin{subfigure}{0.24\textwidth}
    \centering
        \includegraphics[width=\textwidth]{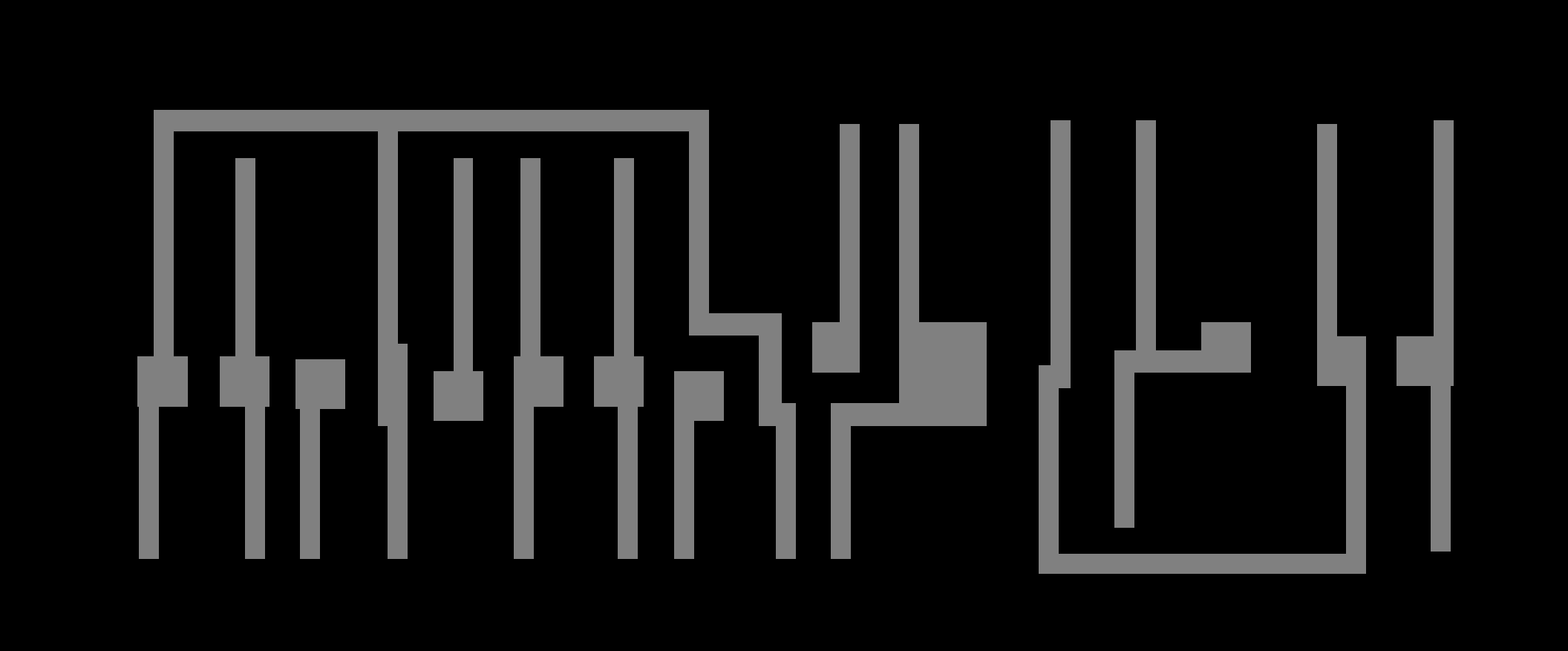}
        \caption{}
        \label{fig:mux4_1_poly}
    \end{subfigure}
    \begin{subfigure}{0.24\textwidth}
    \centering
        \includegraphics[width=\textwidth]{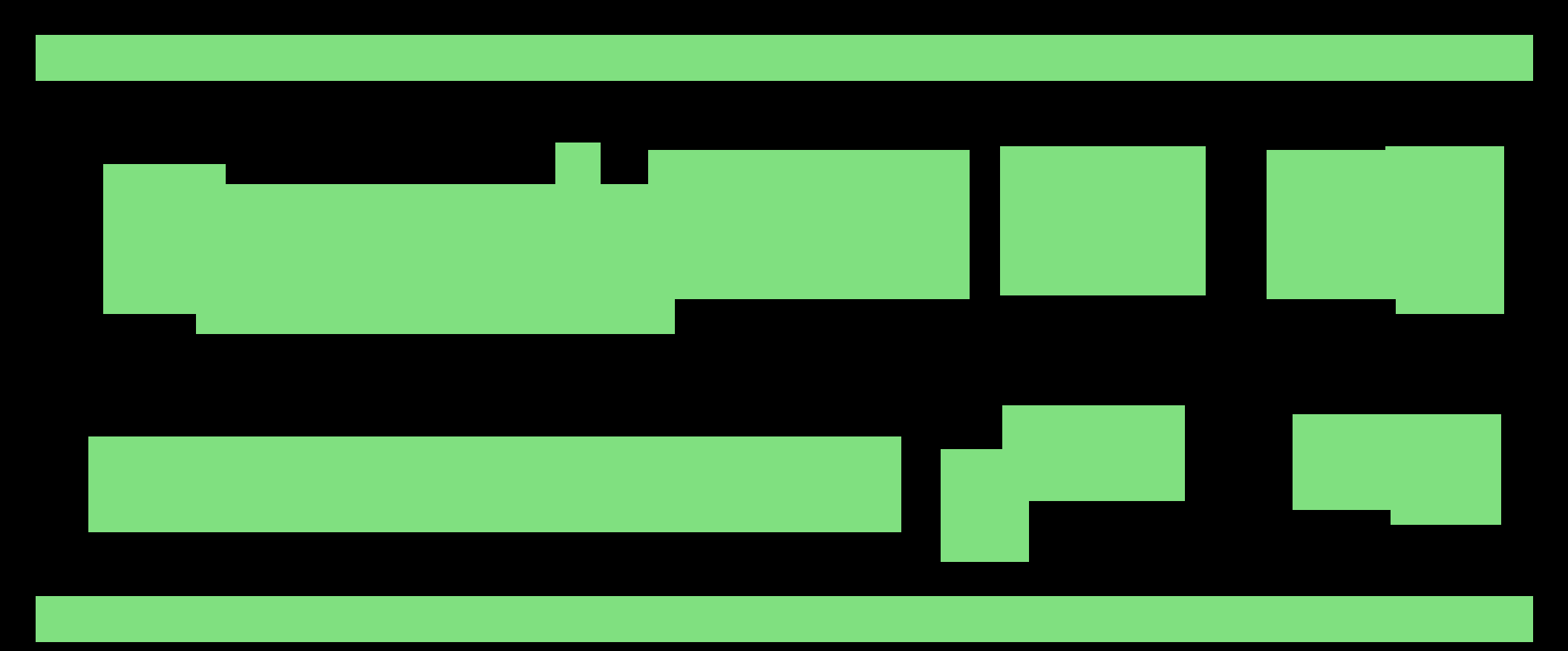}
        \caption{}
        \label{fig:mux4_1_substrate}
    \end{subfigure}
    \caption{Standard cell layout of a $4\times1$ multiplexer ($sg13g2\_mux4\_1$) of IHP $130nm$ PDK (a) Metal 1 template, (b) Contact template, (c) Polysilicon template, and (d) Active substrate template. These particular layer patterns are unique to each standard cell.}
    \label{fig:mux_templates}
\end{figure}

The rasterized set $\{\mathcal{T_R}\}$ spans all the layers that constitute a standard cell. An instance of $\{\mathcal{T_R}\}$ of a $4\times1$ multiplexer is provided in Figure~\ref{fig:mux_templates}, which showcases the metal 1 (Figure~\ref{fig:mux4_1_metal}) and the subsequent layer templates.
However, we call the per-cell dataset a "pseudo-label" because they are ideal structures, devoid of fabrication noise, and are standalone representations, unlike real SEM patches. This varies widely depending on the scenario, as the cells might be repeated multiple times, will be connected to other adjacent cells and can be rotated or scaled in actual SEM images. Hence, the per-cell dataset does not provide a well-labeled ground truth when the inference is carried out in raw SEM patches. \textit{Intuitively, WALDO never sees instance coordinates inside multi-object patches during training, rather it sees standalone representations of each class of cell.} 
Thus, $\mathcal{Q_B}$ constitutes our template query bank.

\subsection{Stage 2: Power Rail Segmentation}
\label{subsec:power_rail_segmentation}

Standard cells in the M1 layer form horizontal rows bounded by $V_{DD}$ and $V_{SS}$ power rails, which appear as prominent, evenly spaced and repetitive bands. Exploiting this periodic structure, we apply Algorithm~\ref{alg:power_rail} to extract row strips. \textcolor{black}{Prior approaches identify power lines through layer-specific contact/via patterns \cite{red_team_vs_blue_team}, \cite{refics}, \cite{hardware_trojanizability} or continuous edge primitives \cite{red_team_vs_blue_team}. } \textcolor{black}{Our power rail localization and segmentation algorithm is PDK-agnostic and does not require prior knowledge of the technology-dependent physical row height. It estimates the apparent row pitch directly from the SEM image, making it adaptive to different image magnifications, row spacings, and even IC layers provided the periodic row/rail structure remains observable. The algorithm's underlying physical hypothesis is that rail bands appear more spatially homogeneous than cell-interior region. }

\begin{algorithm}[!h]
\caption{Layer-Agnostic Periodic Power Rail Localization}
\label{alg:power_rail}
\footnotesize

\KwInput{Input SEM image $I$}
\KwOutput{Power rail localized SEM image $I_P$}

$(I_e,I_s,t_0) \leftarrow \operatorname{Preprocess}(I)$
\tcp*{\textbf{Bilateral filtering, median filtering, CLAHE, Otsu thresholding}}

$D(y) \leftarrow \operatorname{RowStd}(I_s)$
\tcp*{\textbf{Horizontal-uniformity detector}}

$U(y) \leftarrow \operatorname{MinMaxNorm}(\max_y D(y)-D(y))$
\tcp*{$U(y)$: normalized horizontal-uniformity score}

$B(y) \leftarrow \operatorname{BrightnessDescriptor}(I_e,t_0)$
\tcp*{\textbf{Brightness detector: occupancy, intensity and consistency}}

$E(y) \leftarrow \operatorname{MinMaxNorm}\left(
\alpha U(y)+\beta B(y)\right)$
\tcp*{\textbf{Periodic evidence fusion}}

$R(\tau) \leftarrow \operatorname{ACF}(E(y))$
\tcp*{\textbf{Autocorrelation-based periodicity detection}}

$\mathcal{P}_{\mathrm{cand}} \leftarrow
\operatorname{FindPeaks}(R(\tau),\Delta_{\min}=50)$
\tcp*{\textbf{Candidate row-pitch extraction}}

\eIf{$\mathcal{P}_{\mathrm{cand}}=\varnothing$}{
    $Y_{\mathrm{ref}} \leftarrow \{0,H\}$
    \tcp*{\textbf{Fallback}: treat the entire image as one interval}
}{
    $P^\star \leftarrow
    \operatorname{SelectPeriod}(\mathcal{P}_{\mathrm{cand}},R(\tau))$
    \tcp*{\textbf{Select the strongest ACF peak}}

    $Y_0 \leftarrow
    \displaystyle\arg\max_{o\in\{0,\ldots,P^\star-1\}}
    \operatorname{Mean}\{E(o+kP^\star)\}$
    \tcp*{\textbf{Phase estimation}}

    $Y_{\mathrm{raw}} \leftarrow
    \{Y_0+kP^\star \mid 5<Y_0+kP^\star<H-5\}$
    \tcp*{\textbf{Periodic boundary generation}}

    $Y_{\mathrm{ref}} \leftarrow
    \operatorname{LocalSnap}(Y_{\mathrm{raw}},E,\pm12)$
    \tcp*{\textbf{Local boundary refinement}}
}

$I_n \leftarrow $ Power rail localized image 

\Return $I_n$\;

\end{algorithm}

\begin{figure}[!h]
    \centering
    \begin{subfigure}{0.32\textwidth}
        \includegraphics[width=\linewidth]{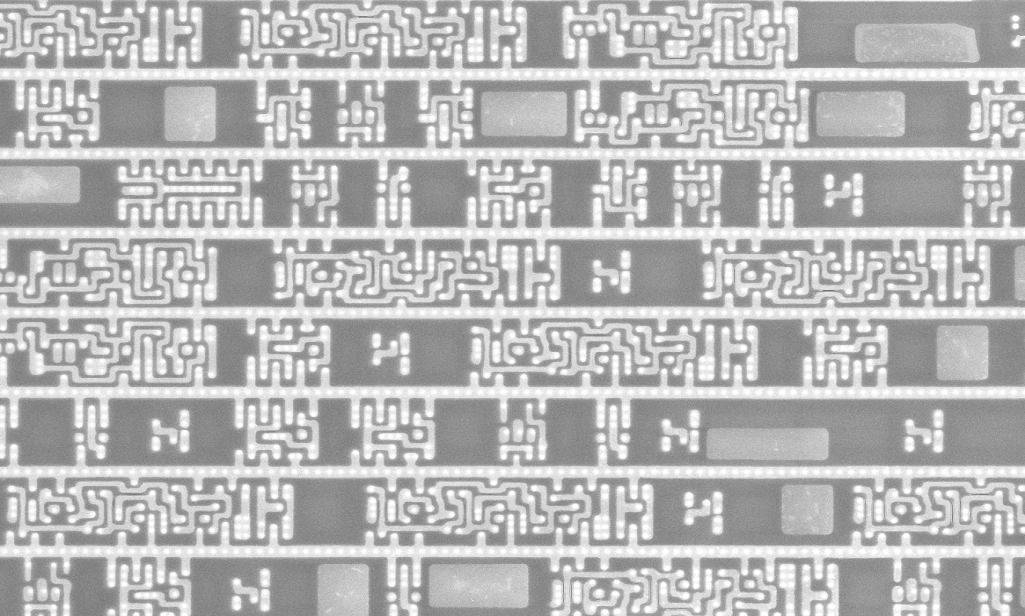}
        \caption{ }
        \label{fig:M1_power_rail}
    \end{subfigure}
    \begin{subfigure}{0.32\textwidth}
        \includegraphics[width=\textwidth]{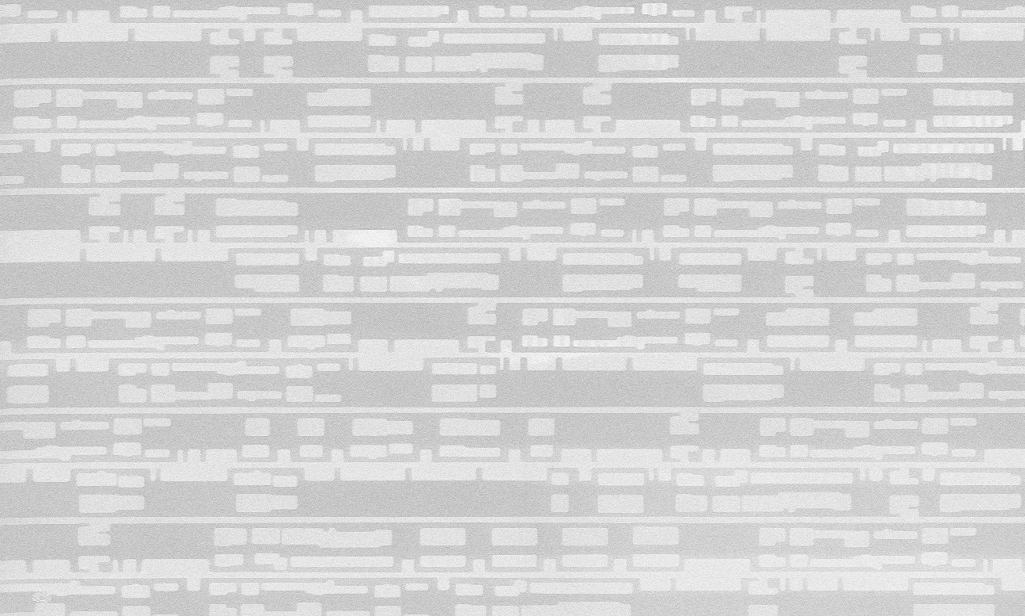}
        \caption{}
        \label{fig:diff_power_rail}
    \end{subfigure}
    \begin{subfigure}{0.32\textwidth}
        \includegraphics[width=\textwidth]{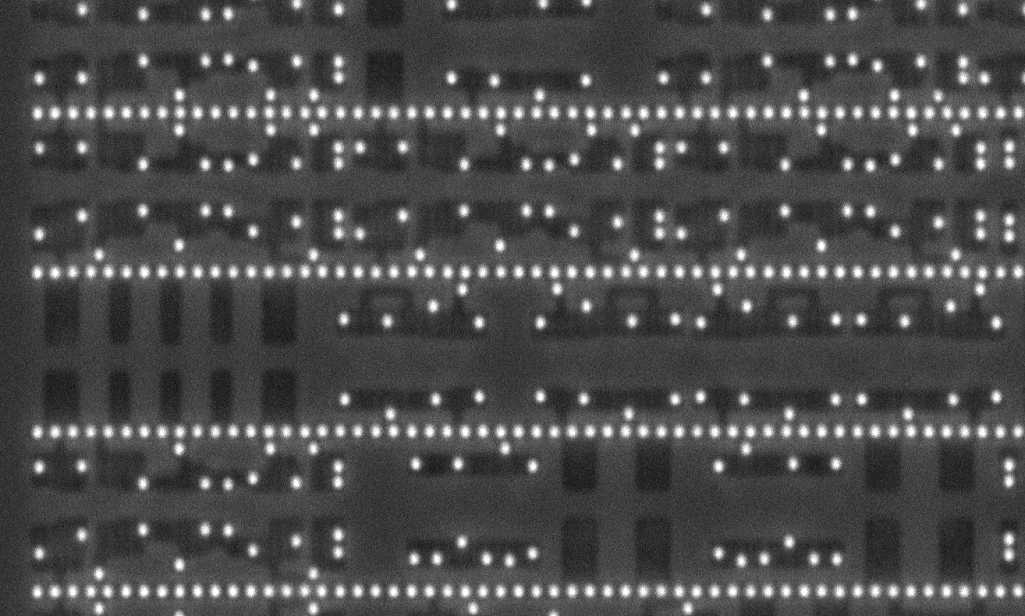}
        \caption{}
        \label{fig:90nm_power_rail}
    \end{subfigure}
    \begin{subfigure}{0.32\textwidth}
        \includegraphics[width=\textwidth]{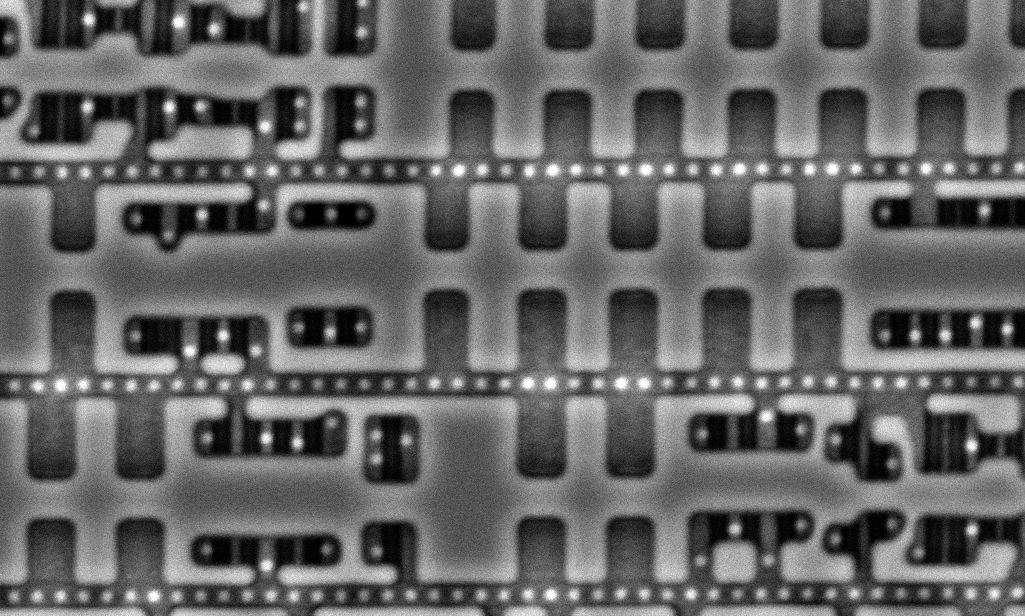}
        \caption{ }
        \label{fig:65nm_power_rail}
    \end{subfigure}
    \begin{subfigure}{0.32\textwidth}
        \includegraphics[width=\textwidth]{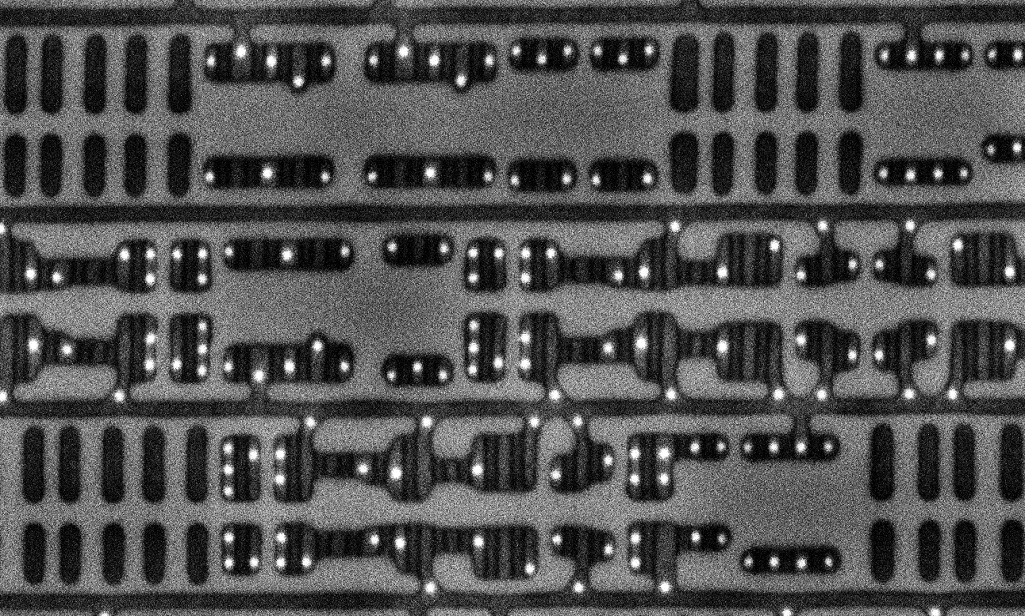}
        \caption{ }
        \label{fig:40nm_power_rail}
    \end{subfigure}
    \begin{subfigure}{0.32\textwidth}
        \includegraphics[width=\textwidth]{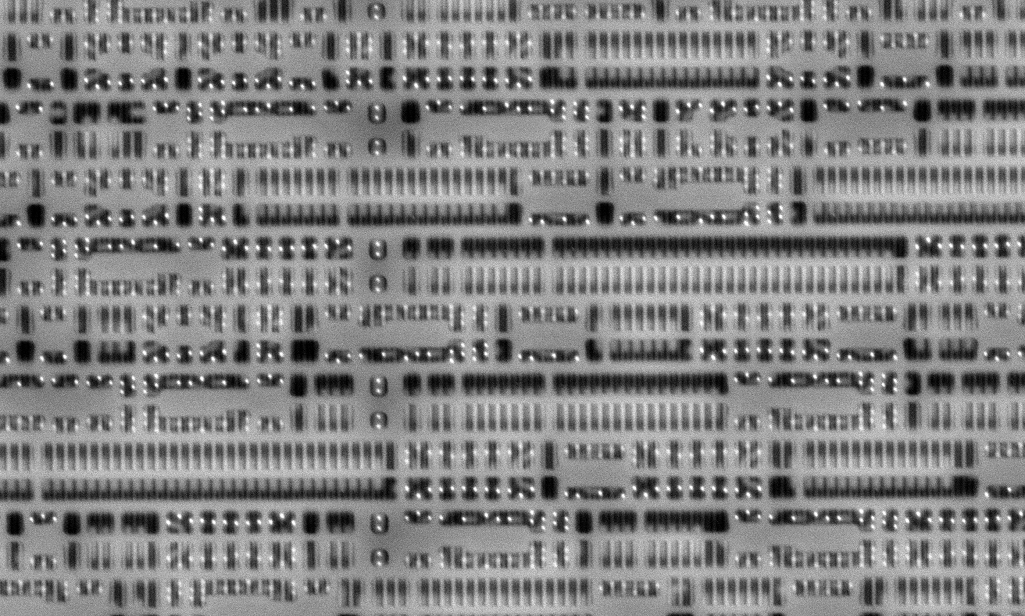}
        \caption{ }
        \label{fig:28nm_power_rail}
    \end{subfigure}
    \caption{\textcolor{black}{Power rail visualizations across different process technology nodes and IC layers: (a) and (b) showcase the M1 and the Diff layers, respectively, of a frontside milled IC, fabricated with $130\ nm$ PDK. (c), (d), (e), and (f) portray backside SEM images of ICs designed with $90\ nm$, $65\ nm$, $40\ nm$, and $28\ nm$ PDKs. The characteristic of the power rails faintly vary in each of the SEM images: (a), (c), and (d) display very clean contact-rich, bright, and homogeneous span of pixel intensities, thus satisfying $U(y)$ and $B(y)$. On the other hand, (b) and (e) display complementary image cues, with (b) possessing narrow strips of bright pixels as power rails, and (e) possessing narrow strips of dark pixel intensities. (f) showcases a bit wider homogeneous set of power rails.}}
    \label{fig:power_rails}
\end{figure}

\textcolor{black}{
The algorithm does not assume that the power rail has one particular physical appearance. Instead, it detects the periodic row organization using complementary image cues that may independently indicate the row boundary: \circled{1} horizontal uniformity ($U(y)$), \circled{2} brightness ($B(y)$), and \circled{3} thin/contact-band structure ($T(y)$). These three image cues are directly derived from the appearances of the power rails across different process technology nodes and layers, including metal1 (M1), contact (CO), polysilicon (poly), and diffusion (Diff). For instance, the power rails in one process node might manifest as a thin and horizontally uniform area, while for another node it might appear as a bright contact-rich uniform area. Moreover, across the Diff layer, the power rails mostly appear as the brightest and horizontally uniform area but not contact-rich. Figure~\ref{fig:power_rails} showcases the aforementioned three observations of power rail manifestation in SEM images of different technology nodes, where Figure~\ref{fig:M1_power_rail} and Figure~\ref{fig:diff_power_rail} correspond to the M1 layer and Diff layer views, respectively, of a $130\ nm$ PDK. Figure~\ref{fig:90nm_power_rail}, \ref{fig:65nm_power_rail}, \ref{fig:40nm_power_rail}, and \ref{fig:28nm_power_rail} correspond to backside imaged SEM layouts of $90\ nm$, $65\ nm$, $40\ nm$, and $28\ nm$ PDKs, respectively.}  This power-rail segmentation approach offers three key advantages: 
      \textcircled{a} \textbf{In-row localization:} Direct cell classification from full patches is inefficient, as localization on full patches frequently produces crops spanning multiple rows. This also reduces the search space for the standard cell localization stage.
      \textcircled{b} \textbf{Estimated Row Pitch:} This methodology encourages an estimation of the row pitch of the underlying PDK. 
      \textcircled{c} \textbf{Reduced Dependence on Manually Annotated Data:} The tool can utilize the generated row strips without requiring a manually annotated SEM training set.

\begin{figure}[htbp]
    \centering
    \includegraphics[width=\linewidth]{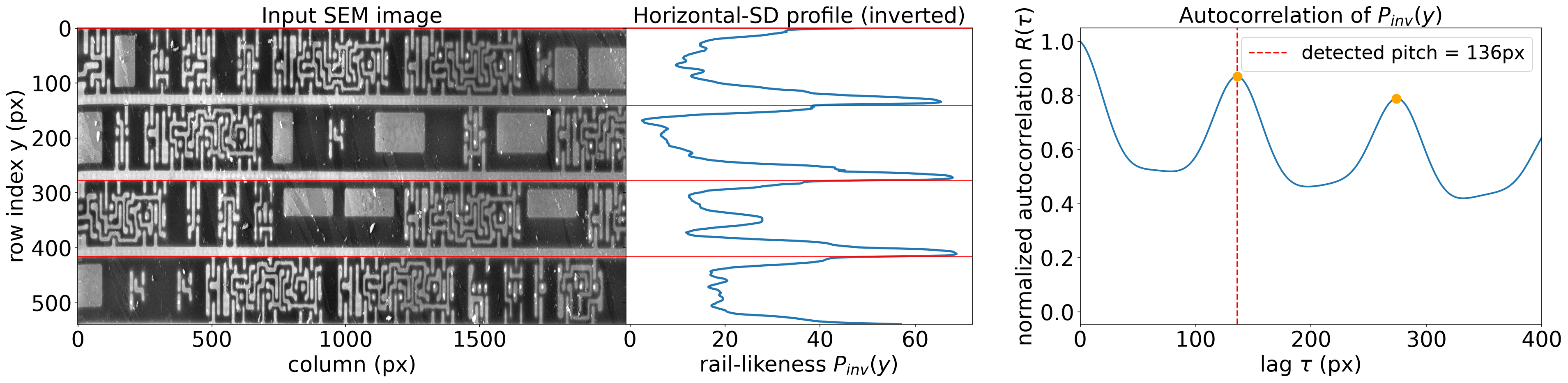}
    \caption{Row-pitch estimation via autocorrelation for a representative SEM image.
      \emph{Left:} the input SEM image, row-aligned with the panel to its right;
      horizontal guide lines mark the algorithm's own detected row boundaries
      (Algorithm~\ref{alg:power_rail}) so that each rail band can be traced directly
      across to its corresponding value. \emph{Center:} the horizontal-SD profile
      $P_{inv}(y)$ used as the rail-likeness signal (Sec.~\ref{subsec:power_rail_segmentation}).
      \emph{Right:} the normalized autocorrelation $R(\tau)$ of $P_{inv}(y)$; the
      algorithm selects the strongest of the two largest peaks subject to a minimum
      spacing of 50\,px, correctly identifying the fundamental pitch (136\,px, dashed
      line) rather than its second harmonic ($\approx$272\,px).}
    \label{fig:autocorrelation_pitch}
\end{figure}

\textcolor{black}{
The fused evidence by combining the three complementary cues is subjected to autocorrelation-based periodicity detection and periodicity validation, followed by phase estimation and local boundary refinement for generating standardized row strips. 
 Given a periodic $P_{inv}(y)$ of pitch $p$, so $P_{inv}(y) \approx P_{inv}(y+p)$, the normalized autocorrelation
\begin{equation}
    R(\tau) = \frac{\sum_{y} P_{inv}(y)\,P_{inv}(y+\tau)}{\sum_{y} P_{inv}(y)^2}
\end{equation}
attains $R(0){=}1$ trivially and a local maximum at every integer multiple of $p$. Estimating $p$ therefore reduces to locating the first non-trivial local maximum of $R(\tau)$, excluding $\tau{=}0$:
\begin{equation}
    p = \operatorname*{arg\,max}_{\tau \,\in\, \{\tau_1,\tau_2\}} R(\tau), \qquad \{\tau_1,\tau_2\} =  \text{first two local maxima of } R(\tau), \ \tau > 0.
\end{equation}}
\textcolor{black}{Figure~\ref{fig:autocorrelation_pitch} shows $P_{inv}(y)$ and $R(\tau)$ for a representative SEM image. The detected pitch (136 px) matches the fundamental $R(\tau)$ rather than its second harmonic ($\approx$272 px).}

\begin{algorithm}[!h]
\caption{Patch Processing, Localization, and Segmentation}
\label{alg:segmentation}
\footnotesize{
\KwInput{SEM images $\mathcal{I}_{sem} = \{I_n\}$; SAM model $G$; quality thresholds
$A_{\min}, A_{\max}$,
$\tau_{iou}, \tau_{stab}$,
$r_{\max}$,
$\tau_{edge}, \tau_{fg}, \tau_{sol}$; NMS threshold $\tau_{IoU}$}

\KwOutput{Segmented patches
$\mathcal{D}_{sem} = \{(x_{n,k}^{sem},m_{n,k}^{sem})\}$}

\ForEach{$I_n \in \mathcal{I}_{sem}$}{
    $I_n' \gets \mathcal{P}(I_n)$
    \tcp*{Preprocess SEM image}

    $\mathcal{M}_n^{SAM}
    \gets \mathrm{SAMAutomaticMaskGenerator}(I_n')$
    \tcp*{Generate candidate masks}

    $\mathcal{M}_n^q \gets \emptyset$\;

    \ForEach{$m_{n,k} \in \mathcal{M}_n^{SAM}$}{

        $A \gets \mathrm{Area}(m)$\;

        \If{$A < A_{\min}$ \textbf{or} $A > A_{\max}$}{
            \textbf{continue}\;
        }

        \If{$\mathrm{predicted\_iou}(m_{n,k}) \leq \tau_{iou}$}{
            \textbf{continue}\;
        }

        \If{$\mathrm{stability\_score}(m_{n,k}) \leq \tau_{stab}$}{
            \textbf{continue}\;
        }

        $r \gets \mathrm{AspectRatio}(m)$\;

        \If{$r > r_{\max}$}{
            \textbf{continue}\;
        }

        $\eta \gets \mathrm{EdgeDensity}(m_{n,k})$\;

        \If{$\eta \leq \tau_{edge}$}{
            \textbf{continue}\;
        }

        $\phi \gets \mathrm{ForegroundOverlap}(m_{n,k})$\;

        \If{$\phi \leq \tau_{fg}$}{
            \textbf{continue}\;
        }

        $\sigma \gets \mathrm{Solidity}(m_{n,k})$\;

        \If{$\sigma \leq \tau_{sol}$}{
            \textbf{continue}\;
        }

        $\mathcal{M}_n^q
        \gets \mathcal{M}_n^q \cup \{m_{n,k}\}$\;
    }

    $\mathcal{M}_n^f
    \gets \mathrm{NMS}(\mathcal{M}_n^q,\tau_{IoU})$
    \tcp*{Suppress overlapping candidate masks}

    \ForEach{$m_{n,k} \in \mathcal{M}_n^f$}{

        $(x_1,y_1,x_2,y_2)
        \gets \mathrm{BBox}(m_{n,k})$\;

        $c_{n,k}
        \gets I_n[y_1:y_2,\,x_1:x_2]$
        \tcp*{Crop the detected cell segment}

        $m_{n,k}^{sem}
        \gets m_{n,k}[y_1:y_2,\,x_1:x_2]$
        \tcp*{Cropped SAM mask}

        $x_{n,k}^{sem}
        \gets c_{n,k} \odot m_{n,k}^{sem}$
        \tcp*{Suppress background pixels}

        $\mathcal{D}_{sem}
        \gets \mathcal{D}_{sem}
        \cup \{(x_{n,k}^{sem},m_{n,k}^{sem})\}$
        \tcp*{Here, $n$ denotes the SEM image and $k$ denotes a detected cell within that image}
    }
}

\Return{$\mathcal{D}_{sem}$}\;
}
\end{algorithm}

\subsection{\textbf{Stage 3: Patch Processing and Segmentation}} \label{subsec:patch_processing}

In the second stage, the model is fed with the SEM patches, $\mathcal{I}_{sem}$. The objective of this stage is to extract candidate cell regions from SEM images using SAM \cite{sam} and refine them via geometric constraints. This process is explained in Algorithm~\ref{alg:segmentation}. Preliminarily, the patches are segmented using SAM in a class-agnostic manner by leveraging \textit{SAMAutomaticMaskGenerator}, which is a zero-shot inference function. 
Since vanilla SAM is not pretrained on this specific dataset, it has no concept of what constitutes a valid standard cell. It will happily return: \circled{1} flat background regions with no structure, \circled{2} masks that cover two adjacent cells, \circled{3} masks that are entirely inside a larger valid mask, \circled{4} tiny noise blobs, \circled{5} elongated stripe artefacts from metal interconnects, \circled{6} incomplete standard cell structures, or even \circled{7} planar filler cells. Hence, we create a filtration module, $SegmentRectifier()$, to refine the segment set proposed by SAM.

$SegmentRectifier()$ is a classical heuristic-based quality-assessment mechanism in the pipeline, tailored to similar datasets. \textcolor{black}{We target nine different properties, which govern the segment cache proposed by SAM and are treated as individual gates that discard illegible segments. Specifically, four features reflect segment shape, two characterize segment contours, and the final three attributes depend on the specific underlying model.} The nine properties encompass: 
the minimum mask area ($A_{min}$), maximum mask area ($A_{max}$), 
minimum edge density ($\tau_{edge}$), minimum foreground overlap ($\tau_{fg}$), 
maximum aspect ratio ($r_{max}$), 
minimum solidity ($\tau_{sol}$), SAM predicted IoU threshold ($\tau_{iou}$), SAM stability threshold ($\tau_{stab}$), and non-maximum suppression ($NMS$). Let $\mathcal{M}$ be a segmented mask proposed by SAM, having height $H$ and width $W$, and distributed across a pixel grid $\{i,j\}$.  We define the nine properties of this mask as follows:

\textcolor{black}{
\textbf{Segment Shape Characterization:} Asks "Is this outline a plausible cell?" These gates target merged cells and filler cells.
\begin{enumerate}
    \item \textbf{Minimum and maximum mask area ($A_{min}$, $A_{max}$):} $Area(\mathcal{M})=\Sigma_i^H\Sigma_j^W \mathcal{M}_{ij}$
This is the $L_0$ norm of the mask, which is the count of the number of non-zero elements in the vector. A mask with $Area\ \textless \ A_{min}$ is either a sub-cellular fragment (a contact, a via, or an incomplete cell), or a noise blob from the binarisation step, and a mask with $Area\ \textgreater \ A_{max} $ is supposedly a multi-cell region.
    \item \textbf{Solidity ($\tau_{sol}$):}
Solidity is another principal property, which estimates the convexity of the target masks. For a contour $\mathcal{C}$ with area $A(\mathcal{C})$ and convex hull $H(\mathcal{C})$:
$Solidity(\mathcal{C})=\frac{A(\mathcal{C})}{A(H(\mathcal{C}))}$
The convex hull $H(\mathcal{C})$ gives us the smallest convex set containing $\mathcal{C}$. By definition $\mathcal{C} \subseteq H(\mathcal{C})$.
$\tau_{sol}$ equals $1$ if and only if $\mathcal{C}$ is convex. It measures how much the actual shape fills the convex hull. Filler cells predominantly exhibit high $\tau_{sol}$ due to the absence of internal M1 polygons.
    \item \textbf{Aspect Ratio ($r_{max}$):} For a mask, $\mathcal{M}$ with a tight bounding box $(x_1,y_1,x_2,y_2)$, 
$r_{max}(\mathcal{M}) = \frac{max(b_w, b_h)}{min(b_w, b_h)}$ where $b_w = x_2-x_1$ and $b_h = y_2-y_1$.
We account for this property because standard cells are designed with fixed aspect ratios constrained by the process design rules.
\end{enumerate}}

\textcolor{black}{
\textbf{Segment Contour Characterization:} Asks "Is there real structure inside, or is it background?" These gates target fragments, background snips, and noise. 
\begin{enumerate}
    \item \textbf{Minimum Edge Density ($\tau_{edge}$):} This is the most important property of the segments.
Let $G=Canny(\mathcal{M})$ be the binary edge map of the mask, where $G_{ij} \in\{{0,255}\}$ refers to the $\{i,j\}^{th}\  pixel\ of\ G$. We get $\tau_{edge}(\mathcal{M})=\Sigma_{i,j}\frac{G_{ij}}{(255\times H\times W)}$. This is the fraction of pixels within the mask's bounding box that are classified as edges. A genuine cell has high $\tau_{edge}$ because the M1 structures produce many strong gradient transitions.
A background snip has nearly constant intensity, so gradient magnitude $\approx$ 0 everywhere inside the mask, thus rendering the corresponding $\tau_{edge}$ close to zero.
    \item \textbf{Foreground Overlap ($\tau_{fg}$):} 
Let $\mathcal{M} \in \{{0,1}\}^{H, W}$ be the SAM mask and $\mathcal{B} \in \{{0,1}\}^{H\times W}$ be the foreground binary mask produced by the preprocessing chain.
The binariser labels a pixel as foreground purely based on intensity; bright pixels are foreground (particles), dark pixels are background (substrate).
$FG\ Overlap(\mathcal{M},\mathcal{B})= \frac{|\mathcal{M} \cap \mathcal{B}|}{|\mathcal{M}|}$
This is the precision of the mask with respect to the binarised foreground, meaning the fraction of the mask's pixels that land on bright-labeled pixels.
\end{enumerate}}

\textcolor{black}{
\textbf{Model Self-Assessment:} Asks "Does the model trust its own mask and are there any duplicate proposals?" These gates target unreliable boundaries and duplicate proposals.
\begin{enumerate}
    \item \textbf{Non-Maximum Supression ($NMS$):}
SAM's grid of $4096$ prompts means many adjacent prompt points fall inside the same physical cell. 
Each produces an independent mask for the same object. 
$NMS$ removes redundant, overlapping bounding boxes (BBox) in object detection, keeping only the most accurate prediction for each object. It calculates the Intersection over Union (IoU) between BBoxes and discards those with a high overlap with the highest-scoring BBox.
    \item \textbf{SAM Quality Scores ($\tau_{iou}, \tau_{stab}$):} SAM's mask decoder generates three candidate masks per prompt and a scalar quality estimate $q \in [0,1]$ for each, which is called predicted IoU ($\tau_{iou}$). 
This is the decoder's self-assessment of how well the mask aligns with the object at the prompt location.
The stability score ($\tau_{stab}$) measures how robustly the mask boundary is determined. 
Background snips and artefacts typically fail this because their boundaries are diffuse, and thus the encoder cannot find a sharp edge to localize against.
\end{enumerate}}

\subsection{\textbf{Stage 4: Inference on Segmented Crops}} \label{subsec:bootstrap}

At this stage, we evaluate how confidently WALDO identifies each cell in the SEM patches. \textit{This step enables us to fill the domain gap between ideal GDSII masks and noisy SEM crops.} Following row-wise localization and granular standard cell identification, the segmented SEM instances are being classified against the available PDK standard cell library to assign each detected instance its corresponding cell identity and spatial bounding box. Since we consider a scenario where the user has no ground truth or well-labeled data, which is a fair judgment because - first, the dense distribution of standard cells in the layout of an IC makes manual annotations infeasible and second, even if the user manages to annotate a few patches, it will still be impossible for them to add handcrafted annotations to every cell in the layout. Hence, we consider the original template label as the ground truth ($\mathcal{A}_{gt}$), from which the predicted mask is labeled. We finetune a CNN classifier on the PDK-derived dataset. At every epoch, the CNN classifier infers on the SEM segments and backpropagates a combination of the differentiable IoU (soft IoU) loss ($iou_{loss}$) and cross-entropy loss ($ce_{loss}$). \textcolor{black}{The entire training mechanism can be summarized as:}

\textcolor{black}{$$iou_{loss} = \frac{1}{B} \sum_{b=1}^{B} \sum_{c=1}^{K} p_\theta(c|x_b^{sem}) \left[ 1-\mathrm{sIoU} \left( m_b^{sem}, M_c^{GDS} \right) \right] $$}

\textcolor{black}{while the total loss is
$$Total_{loss} = \alpha \times ce_{loss}
        +\beta \times iou_{loss}$$}

\textcolor{black}{Therefore, this is a differentiable forward pass on SEM data whose output is used to generate an auxiliary training loss. We call this loss function a \textit{SEM consistency loss.} The CNN learns \textit{"What does each standard cell look like in the clean PDK query bank?"}, while also simultaneously exploring \textit{"Which class is geometrically consistent with this noisy SEM observation?"}} This process is described in Algorithm~\ref{alg:evaluation}.

\begin{algorithm}[htbp]
\caption{Standard-Cell Classification of Segmented SEM Patches}
\label{alg:evaluation}
\footnotesize{

\KwInput{Template Query Bank $\mathcal{Q_B}$; filtered mask sets $\{\mathcal{M}_j^f\}$; segmented SEM patches
$\mathcal{D}_{sem}=
\{(x_b^{sem},m_b^{sem})\}_{b=1}^{N}$;
loss weights $\alpha$ and $\beta$}

\KwOutput{Trained classifier $f_{\theta}$; classified SEM cell map $\mathcal{A}_{sem}$}

Construct class set $\mathcal{C}=\{c_1,\ldots,c_K\}$ from $\mathcal{Q_B}$\;

Initialize CNN classifier $f_{\theta}$ with ImageNet weights and $K$ output classes\;

\ForEach{epoch}{
    
    Train $f_{\theta}$ on $\mathcal{Q_B}$ using $ce_{loss}$\;

    Obtain class probabilities for segmented SEM patches:
    $
    P_S^b(c)
    \leftarrow
    \mathrm{softmax}
    \left(f_{\theta}(x_b^{sem})\right),
    $
    
    Compute the probability-weighted SEM consistency loss: $iou_{loss}$
    
    Backpropagate:
    $\alpha \times ce_{loss} + \beta \times iou_{loss}$\
    \tcp*{$\alpha$ and $\beta$ weight the classification and SEM consistency losses}
    
    Update $\theta$ using Adam\;
    
    Evaluate $f_{\theta}$ on the validation and test subsets of $\mathcal{Q_B}$\;
}


$\mathcal{A}_{sem}\leftarrow\emptyset$\;

\ForEach{$(x_b^{sem},m_b^{sem})\in\mathcal{D}_{sem}$}{
    
    $P_b(c)\leftarrow
    \mathrm{softmax}
    (f_{\theta}(x_b^{sem}))$\;
    
    $\hat{\mathcal{T}}_{R,b}
    \leftarrow
    \arg\max_{c\in\mathcal{C}} P_b(c)$\
    \tcp*{Predicted standard-cell identity}
    
    $q_b
    \leftarrow
    \max_{c\in\mathcal{C}} P_b(c)$\
    \tcp*{Classification confidence}
    
    $\mathcal{A}_{sem}
    \leftarrow
    \mathcal{A}_{sem}
    \cup
    \{(BBox_b,
    \hat{\mathcal{T}}_{R,b},
    q_b)\}$\;
}

\Return{$f_{\theta},\mathcal{A}_{sem}$}\;

}
\end{algorithm}

\subsection{Stage 5: Standard Cell Map Extraction and Layout Orientation Detection}

\textcolor{black}{
At the final stage, the classified instances of SEM segments are arranged according to their original row and horizontal position, thereby forming a complete standard cell map of the imaged region. For each identified cell, its corresponding PDK-derived template is retrieved from the standard cell library and contoured to the detected SEM bounding box, enabling the construction of a rasterized M1-equivalent representation on the same coordinate system.}
\textcolor{black}{
For $V_{DD}$/$V_{SS}$ detection, the method exploits the inherent polarity of standard cell rows. The classified SEM instances are compared with the canonical PDK cell templates and their vertically flipped counterparts to determine whether a row follows the $V_{DD}$-up/$V_{SS}$-down or $V_{DD}$-down/$V_{SS}$-up orientation. Based on the inferred row polarity, the corresponding top and bottom row-level structures are assigned as $V_{DD}$ and $V_{SS}$, respectively. The identified power rails are then incorporated into the reconstructed row with corresponding M1 structures, without the inter-cell connections.}  
\textcolor{black}{
Thus, the combined procedure produces \circled{i} the location and identity of individual standard cells, \circled{ii} the orientation of each cell row, and \circled{iii} the corresponding $V_{DD}$/$V_{SS}$ assignment, enabling reconstruction of a structured standard cell map from the SEM imagery.}


\section{Experimental Validation}
\label{sec:results}
In this section, we discuss our experimental validations and evaluate the robustness of the two proposed frameworks under the following scenarios. We consider two different verticals to map the alignment of our workflows to the proposed threat model. 
The evaluation comprises three in-house fabricated ICs at $130\text{ nm}$ (IHP and SkyWater) and four additional benchmark technology nodes, yielding six technology-node datasets in total.
The image dataset generation process and the target benchmark dataset are further elaborated in Sections~\ref{subsec:onsite_dataset} and \ref{subsec:benchmark}. We train and evaluate our models on an Nvidia A40 GPU with 44GB VRAM. We validate the correctness of our proposed tool in Sections~\ref{subsec:waldo_results} and ~\ref{subsec:clue_result}. 


\subsection{Onsite Image Dataset Generation and Evaluation} \label{subsec:onsite_dataset}
We capture high-resolution layout patches using our in-house Carl Zeiss Crossbeam 340 SEM model. We perform an iterative process of ion milling and imaging to reach the M1, CO, poly, and Diff layers of the standard cells. \textcolor{black}{The evaluation dataset spans three five-metal-layer ICs featuring an embedded Hardware Security Module (HSM). Two of these ICs share an identical design fabricated in the open-source IHP $130\text{ nm}$ Bipolar Complementary Metal-Oxide Semiconductor (BiCMOS) process, while the third belongs to a separate design fabricated in the open-source SkyWater $130\text{ nm}$ Complementary Metal-Oxide Semiconductor (CMOS) process}. To extract planar layouts of the target IC, we utilize a Leica EM TIC 3X Broad Ion Beam (BIB) milling machine. 

\subsection{Benchmark Image Dataset Evaluation} \label{subsec:benchmark}
\textcolor{black}{We showcase the generalizability of our proposed methodology by subjecting our algorithms to a publicly available benchmark SEM dataset, 
published in \cite{red_team_vs_blue_team}. 
This dataset is a comprehensive backside SEM image bundle of four progressively smaller technology nodes, captured from real-world ICs \cite{red_team_vs_blue_team}. Each folder houses image tiles spanning the entire IC layout, including the seal rings. Thus, we extract the SEM patches corresponding to the logic core, where the power rails are considerably visible. The target image dataset comprises SEM samples across four technology nodes: $1024$ patches for $90\text{ nm}$, $1764$ for $65\text{ nm}$, $3249$ for $40\text{ nm}$, and $2916$ for $28\text{ nm}$. }


\subsection{Phase 1 Evaluation: Found the CLUE}
\label{subsec:clue_result}


\begin{figure}[h]
\centering
\begin{subfigure}{0.49\textwidth}
    \includegraphics[width=\linewidth]{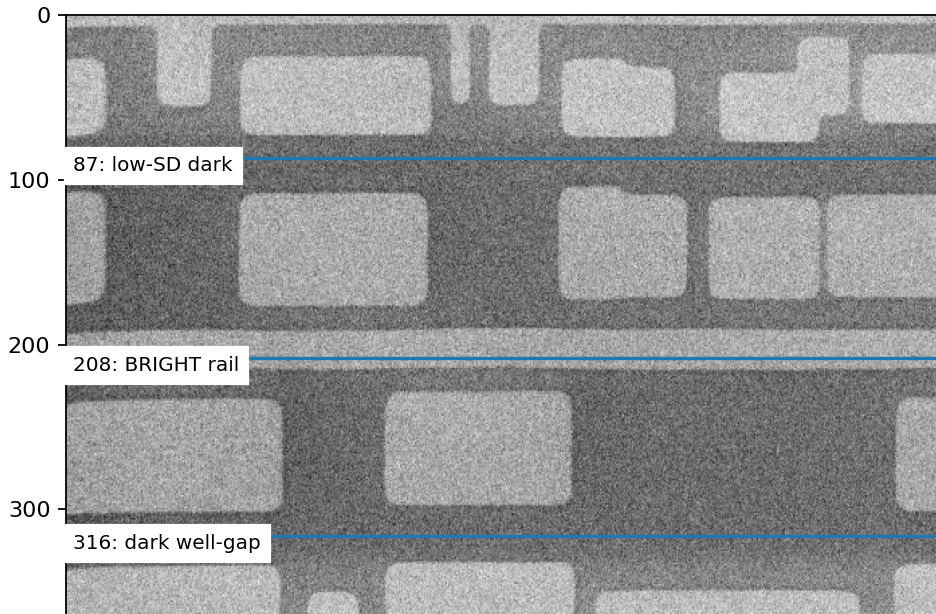}
    \caption{}
    \label{subfig:diff_annotated_with_well_gap}
\end{subfigure}\hfill
\begin{subfigure}{0.44\textwidth}
    \includegraphics[width=\linewidth]{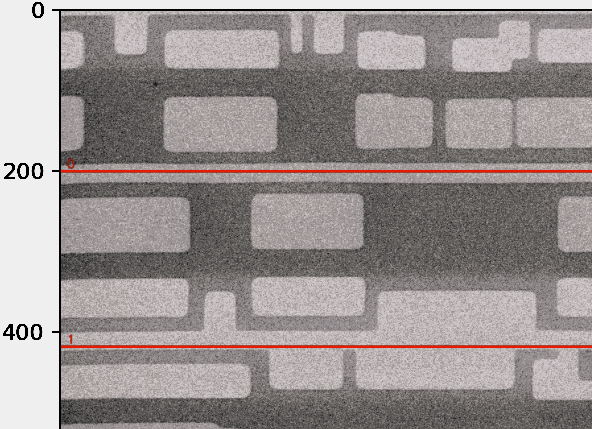}
    \caption{}
    \label{subfig:rowseg_activesubstrate}
\end{subfigure}\hfill

\caption{\textcolor{black}{Segmentation results of Diff layer: (a) An SEM image, displaying the Diff layer of a BiCMOS IC. The deceptive horizontally uniform well-gap gets incorrectly identified as power rails. In contrast, (b) displays the correctly detected row boundaries of the same SEM patch. }}
\label{fig:combined_results_activesubstrate}
\end{figure}

\textcolor{black}{CLUE \textit{for} WALDO identifies the periodic organization of standard-cell rows through complementary image cues rather than relying on a fixed physical manifestation of the power rail. Depending on the imaged process layer and SEM contrast, the periodic evidence may arise from horizontally uniform rail structures, bright rail regions, contact-rich bands, or combinations thereof. The method therefore separates periodicity estimation from the physical appearance of any individual layer-specific primitive. We leverage the publicly available datasets proposed in \cite{red_team_vs_blue_team} in addition to our own dataset to rank the performance of our proposed algorithms. Especially, the power rail segmentation algorithm, cell localization, and cell segmentation algorithm are tested across all of the aforementioned image datasets to analyze the generalization of our methodology.}

\begin{figure}[!h]
    \centering
    \includegraphics[width=\linewidth]{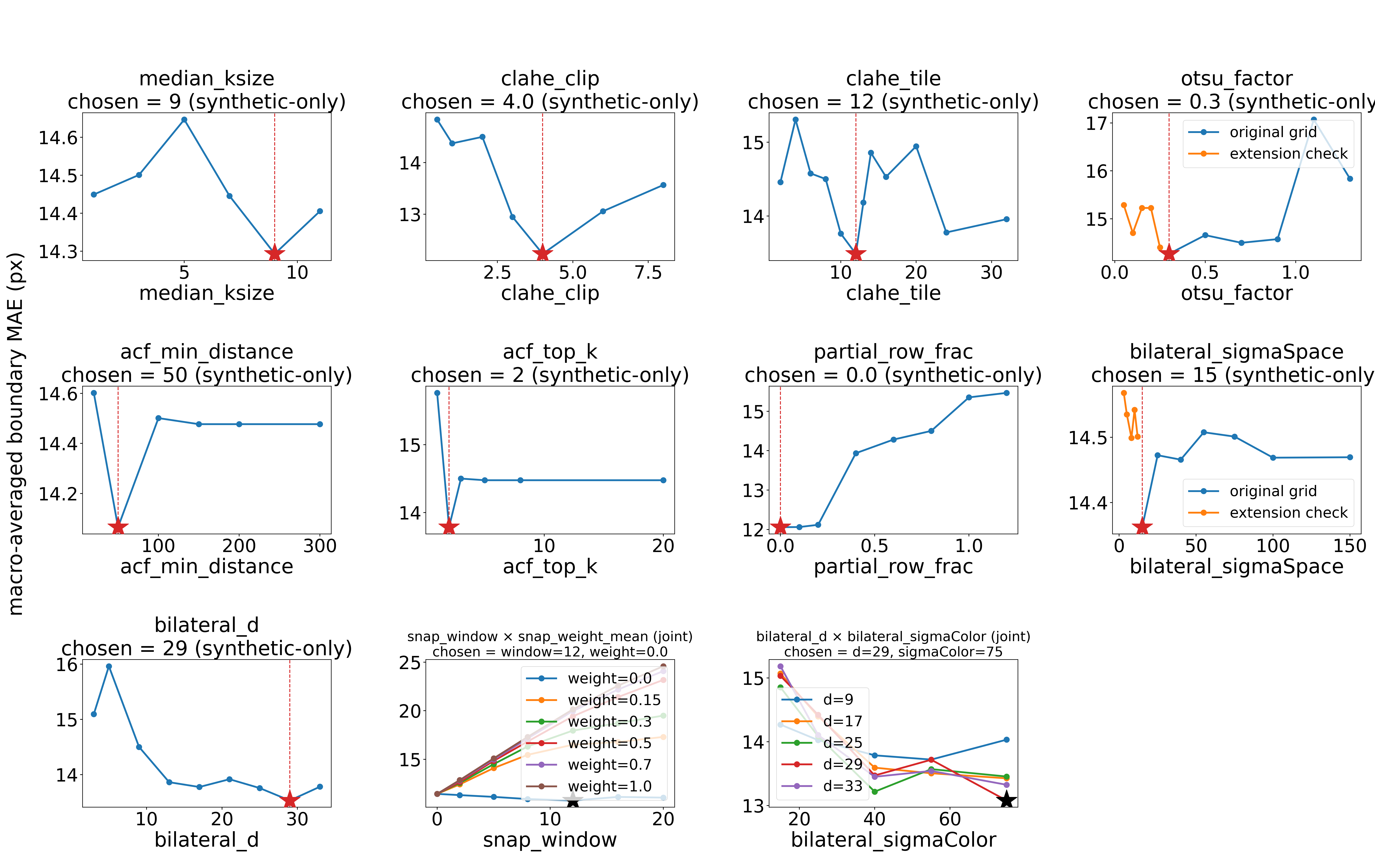}
    \caption{Synthetic-only hyperparameter sweep for Algorithm~\ref{alg:power_rail}.
    Each panel shows macro-averaged boundary MAE (px) against the swept value of one
    parameter, with the chosen value marked ($\star$); dashed vertical lines mark the
    chosen value where applicable. The bottom two panels show the two parameter pairs
    found to interact (\texttt{snap\_window} $\times$
    \texttt{snap\_weight\_mean} and \texttt{bilateral\_d} $\times$
    \texttt{bilateral\_sigmaColor}), swept jointly rather than independently.}
    \label{fig:row_segmentation_hyperparameter_graphs}
\end{figure}

\textcolor{black}{Figure~\ref{subfig:rowseg_activesubstrate} shows a successful power rail localisation, where the underlying exposed layer is the Diff layer of an IC fabricated using a $130\ nm$ BiCMOS PDK. All stage-specific hyperparameters are selected via a systematic sweep over synthetically generated images (51 conditions $\times$ 30 seeds) spanning the observed row-pitch range (17--870\,px) under varying noise, contrast, rail occlusion, and non-periodic content, since pixel-accurate rail ground truth is unavailable for real SEM images; full sweep curves are provided in the Figure~\ref{fig:row_segmentation_hyperparameter_graphs}. }

\begin{figure}[!h]
    \centering
    \begin{subfigure}{0.45\textwidth}
        \includegraphics[width=\linewidth]{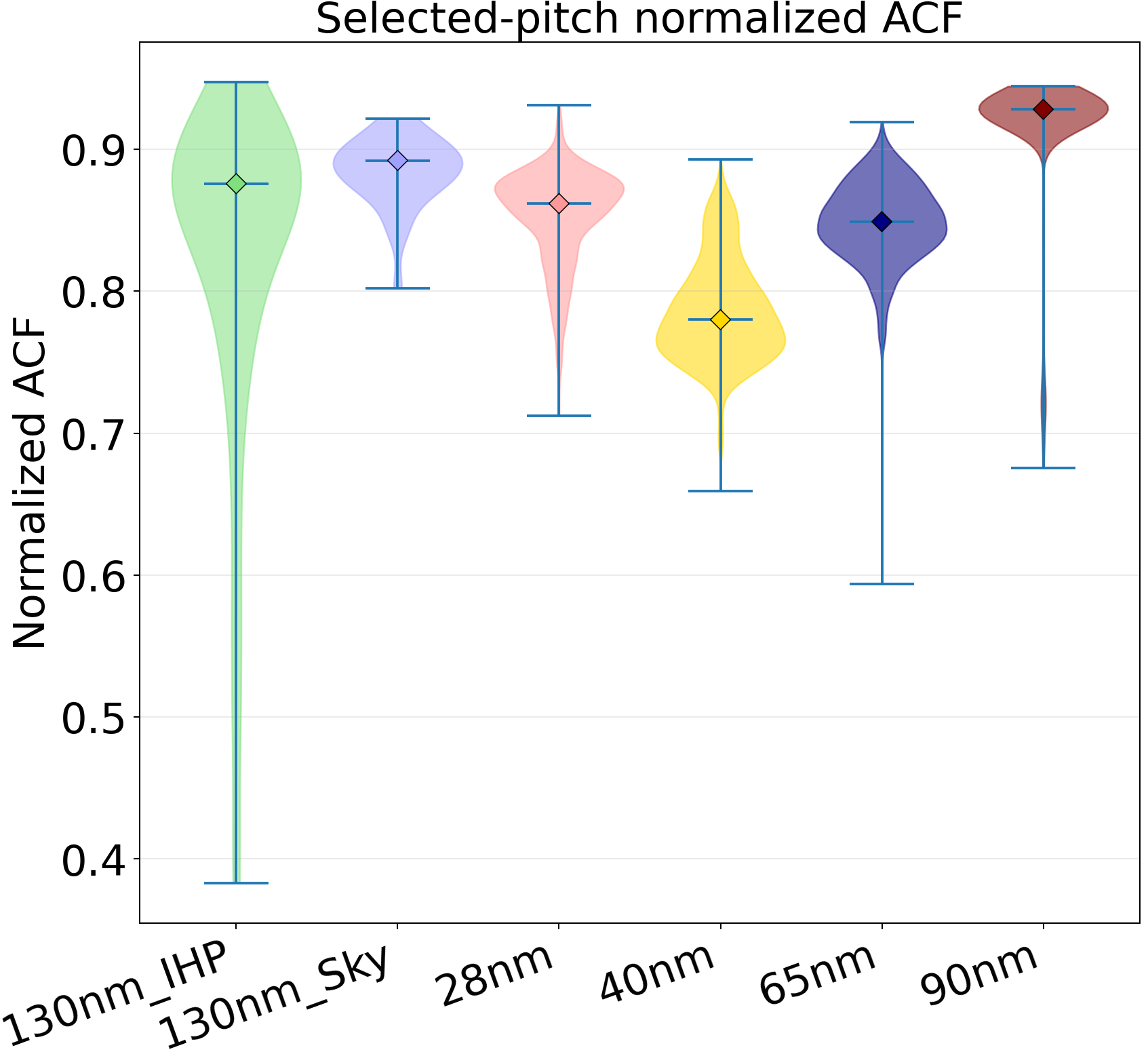}
        \caption{ }
        \label{fig:normalized_acf}
    \end{subfigure}
    \begin{subfigure}{0.45\textwidth}
        \includegraphics[width=\textwidth]{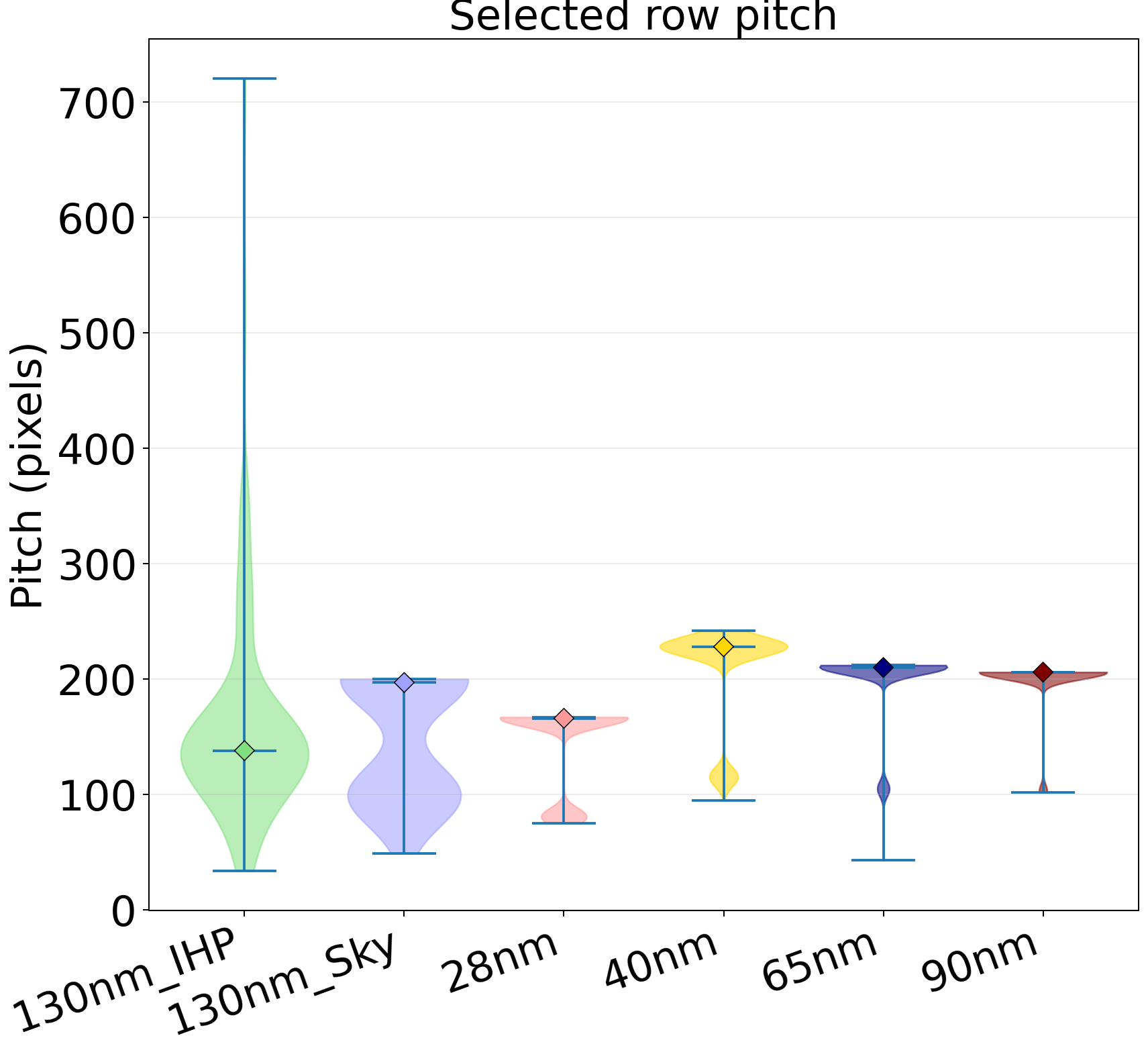}
        \caption{}
        \label{fig:selected_row_pitch}
    \end{subfigure}
    \begin{subfigure}{0.45\textwidth}
        \includegraphics[width=\textwidth]{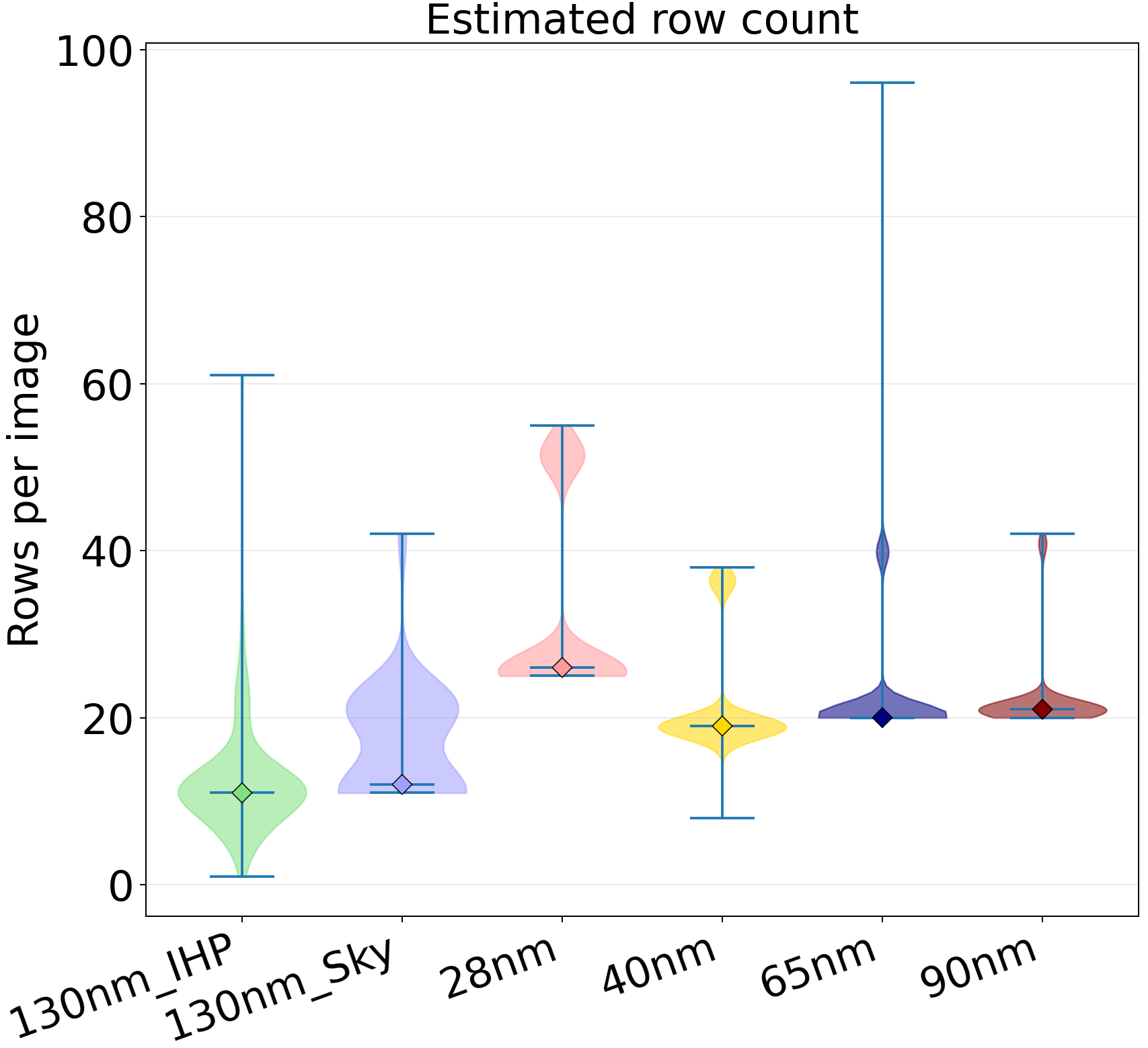}
        \caption{}
        \label{fig:estimated_row_count}
    \end{subfigure}
    \begin{subfigure}{0.45\textwidth}
        \includegraphics[width=\textwidth]{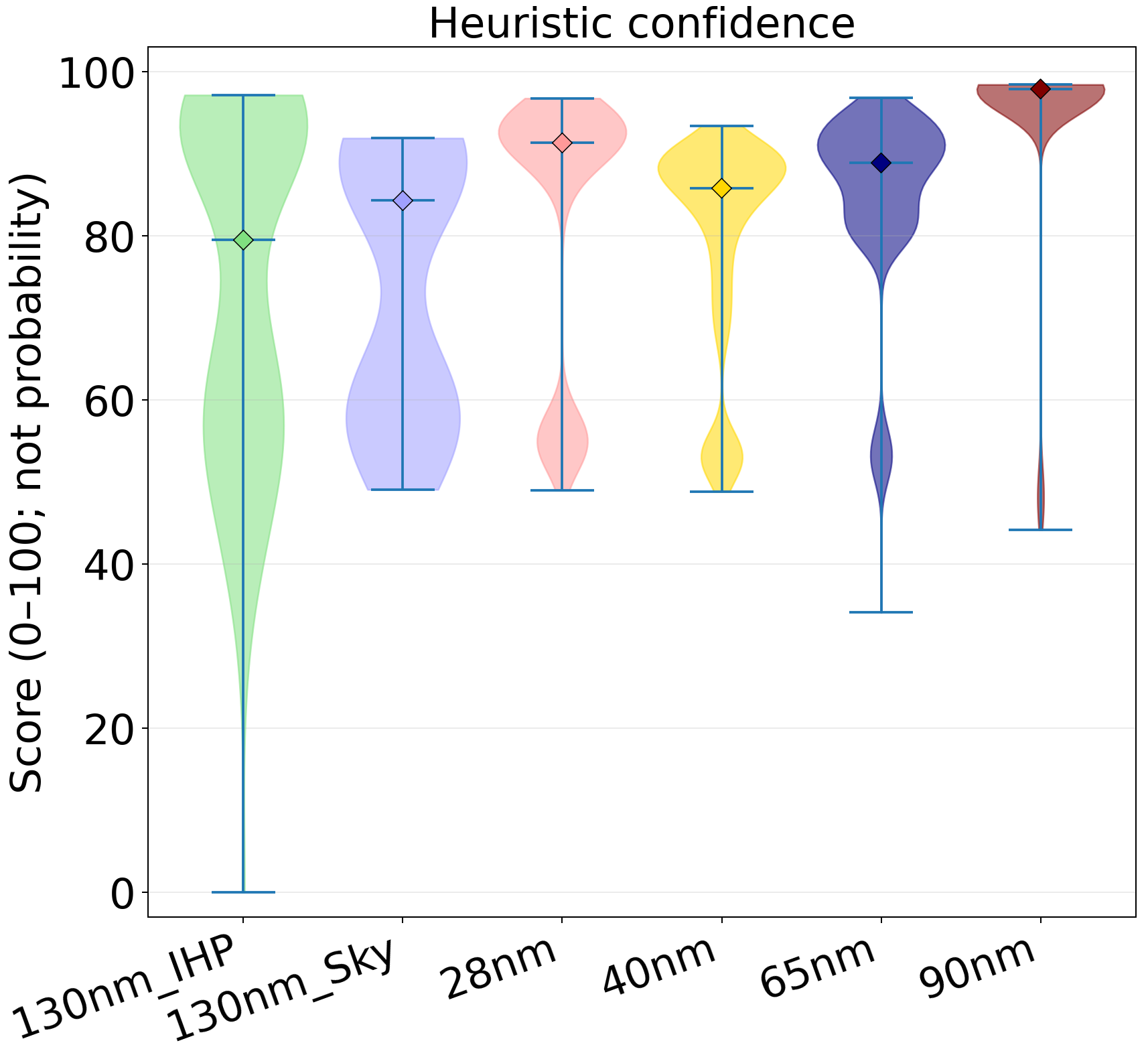}
        \caption{ }
        \label{fig:confidence}
    \end{subfigure}
    \caption{Performance analysis of CLUE across six different PDKs; estimations are based on (a) normalized ACF of selected row pitch, (b) selected row pitch distribution, (c) estimated row count, and (d) heuristic confidence score. }
    \label{fig:clue_confidence}
\end{figure}

\begin{table}[!h]
\caption{Manually evaluated micro precision, micro recall, and micro F1-score across all six technology nodes for a subset of SEM images.}
\label{tab:evaluation_clue}
\centering
\footnotesize
\begin{tabular}{|c|c|c|c|c|}
\hline
\textbf{\begin{tabular}[c]{@{}c@{}}Technology\\ Node\end{tabular}} & \textbf{\# Images} & \textbf{micro Precision} & \textbf{micro Recall} & \textbf{\begin{tabular}[c]{@{}c@{}}micro\\ F1-score\end{tabular}} \\ \hline
130 nm IHP & 100 & 0.9115 & 0.7987 & 0.8514 \\ \hline
130 nm SkyWater & 32 & 0.92 & 0.755 & 0.842 \\ \hline
90 nm & 50 & 0.925 & 1 & 0.961 \\ \hline
65 nm & 50 & 0.942 & 1 & 0.97 \\ \hline
40 nm & 50 & 0.86 & 0.95 & 0.9 \\ \hline
28 nm & 50 & 0.771 & 1 & 0.87 \\ \hline
\end{tabular}
\end{table}

\textcolor{black}{For a cross-technology evaluation of CLUE, we explore SEM images from the benchmark dataset \cite{red_team_vs_blue_team}. Due to the unavailability of ground truth, we derive a heuristic confidence score of CLUE derived from the estimated row counts, selected row pitch normalized ACF, and the corresponding selected row pitch. Figure~\ref{fig:clue_confidence} showcases the distributions of the aforementioned attributes across the six PDKs. Even though the image dataset distribution is skewed across all the technology nodes, the medians for the heuristic confidence score curves appear within the range $80-100$, with $90\text{ nm}$ nearing a high score of $98$. This validates our approach of unsupervised, layer-agnostic, and PDK-agnostic power rail detection methodology. Since the $130\text{ nm}$ image datasets consist of variably magnified SEM images, the corresponding normalized ACF distribution curves \ref{fig:normalized_acf} span a wider area. Thus, for calibration of our heuristic confidence score, we manually evaluate the $130\text{ nm}$  datasets along with a subset of $50$ SEM images belonging to the remaining technology nodes. Table~\ref{tab:evaluation_clue} represents the corresponding micro precision, micro recall, and micro F1-score. We calculate the aforementioned metrics based on \circled{1} all referenced power rails ($A_R$), \circled{2} correctly predicted rails ($C_P$), and \circled{3} all predicted rails ($A_P$). As evident from the micro F1-scores, CLUE performs sufficiently well across all the technology nodes.}

\begin{figure}[h]
    \centering
    \begin{subfigure}{0.4\textwidth}
        \includegraphics[width=\linewidth]{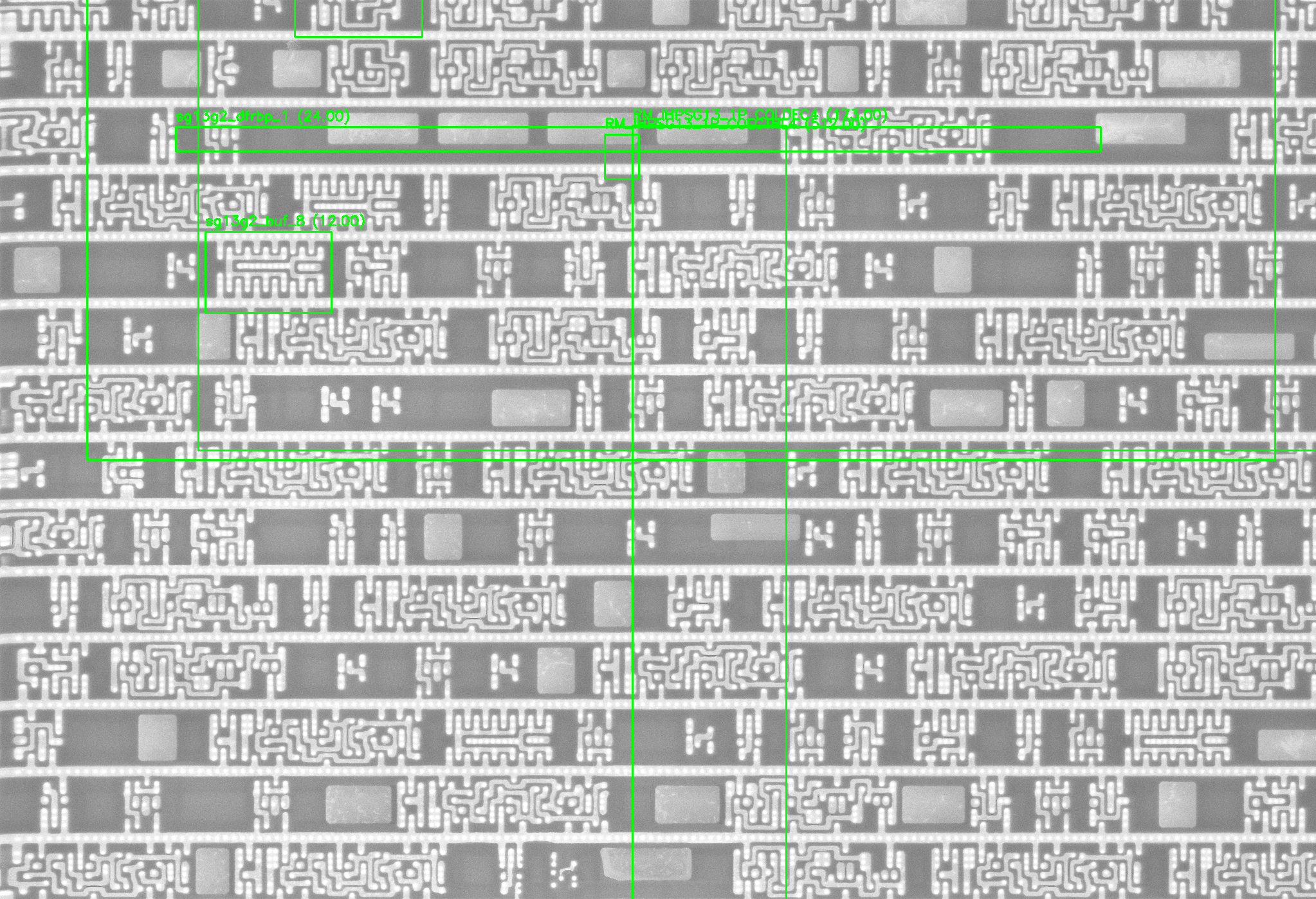}
        \caption{ }
        \label{fig:only_sift}
    \end{subfigure}
    \begin{subfigure}{0.4\textwidth}
        \includegraphics[width=\textwidth]{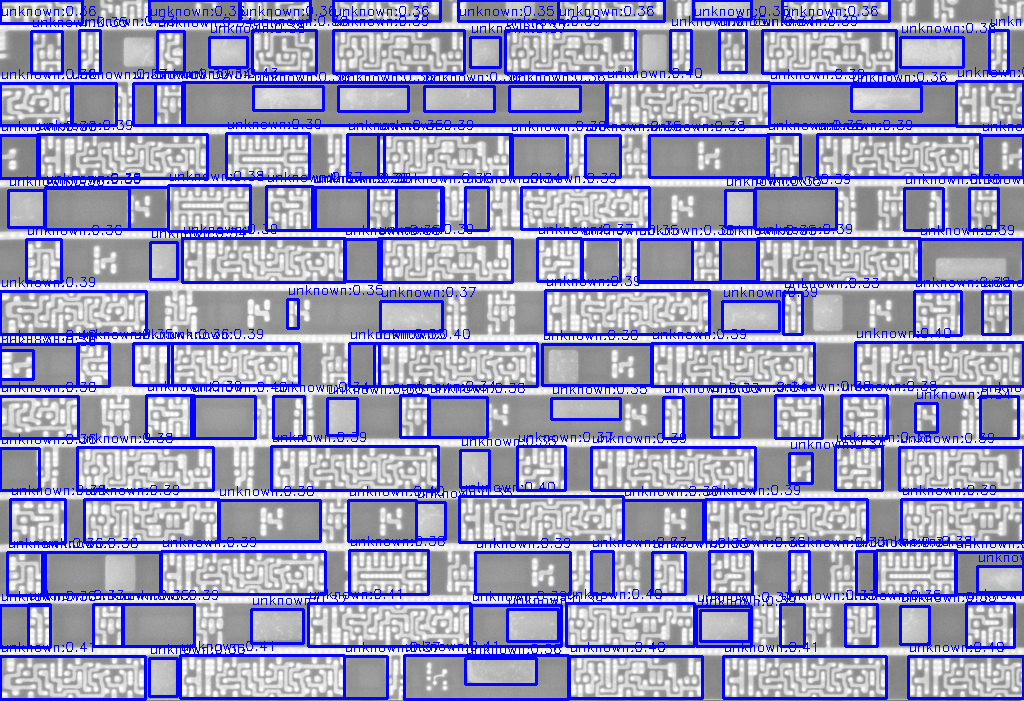}
        \caption{}
        \label{fig:only_sam_last10}
    \end{subfigure}
    \hfill
    \begin{subfigure}{0.4\textwidth}
        \includegraphics[width=\textwidth]{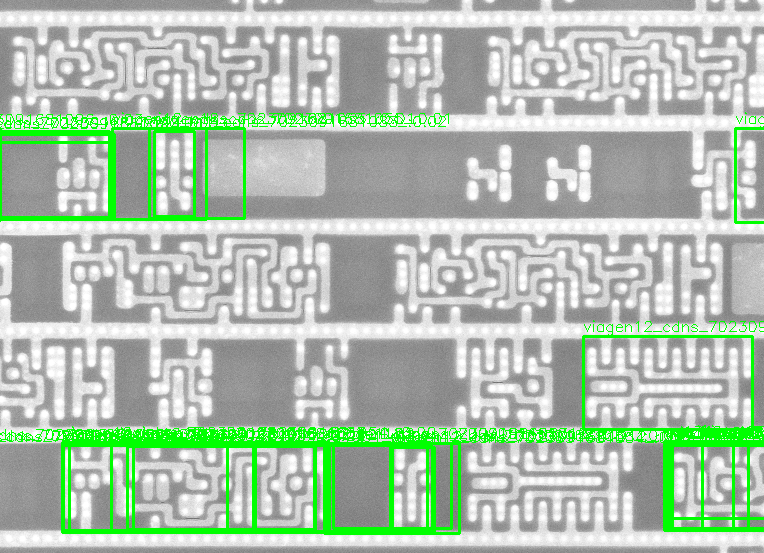}
        \caption{}
        \label{fig:sam_maskprompt}
    \end{subfigure}
    \begin{subfigure}{0.4\textwidth}
        \includegraphics[width=\textwidth]{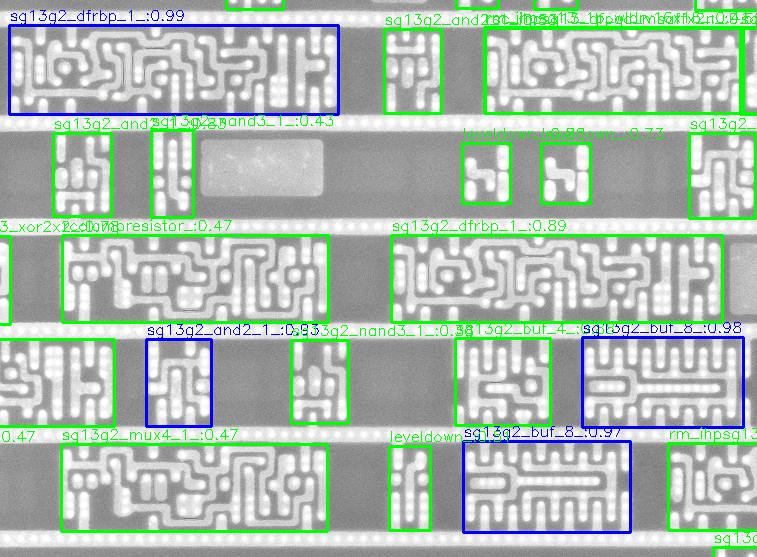}
        \caption{ }
        \label{fig:waldo_last10}
    \end{subfigure}
    \caption{SEM patches segmented and annotated by (a) only SIFT, (b) only $SAMAutomaticMaskGenerator()$, (c) $SAMPredictor()$ with GDSII Reference Masks and Classifier Head, and (d) \textbf{WALDO}: $SAMAutomaticMaskGenerator()$ with $SegmentRectifier()$ and Classifier Head.}
    \label{fig:overlays}
\end{figure}

\subsection{Phase 2 Evaluation: Found WALDO}          \label{subsec:waldo_results}

In this stage, we evaluate our tool, WALDO. 
For this, we first generate $\mathcal{Q_B}$, and then we augment each cell structure with random rotations, affine transformations, scaling, and cropping, along with adding Gaussian noise and salt-and-pepper noise. The IHP PDK has more than $334$ classes of such cells. However, we limit the classes to logic cells, as our goal is to decipher the standard cell map of the target IC. 
After augmentation, we achieve a total count of $14{,}564$ images, including the M1 and CO templates for all the cells.

Figure~\ref{fig:overlays} showcases an overview of the different methods that we explore to automatically segment and annotate the SEM patches. Figure~\ref{fig:only_sift} displays a na\"ive annotation method, where we apply a classical CV method, Scale Invariant Feature Transform (SIFT) \cite{sift}, to annotate the standard cells in the images. As evident from the figure, this method fails across all levels because it is not able to detect a lot of standard cells.  We provide the keypoints and descriptors of each GDSII-derived cell to SIFT, which allows it to look for the same image vectors in the SEM images. However, our golden dataset constitutes standalone ideal polygons of the standard cells and possesses very sharp edges. In contrast, the SEM images comprise multiple instances of different cells, along with a noisy background. This prevents SIFT from deciphering the exact match of a cell instance in the SEM image. In Figure~\ref{fig:only_sam_last10}, we demonstrate the capability of $SAMAutomaticMaskGenerator()$. $SAMAutomaticMaskGenerator()$ works in a class-agnostic manner by placing a uniform grid of $N\times N$ point prompts across the image and for each point returns the best binary mask $M\in {\{0{,}1\}}^{H\times W}$ it can find. Since we do not finetune SAM, due to the unavailability of manually annotated SEM images, which also is a daunting job, the automatic segmentation yields a lot of redundant and incorrect segments. Hence, the figure displays a lot of redundant marked boxes. Another way of using SAM is to leverage the $SAMPredictor()$, which works in a slightly different way. Instead of scanning the whole image, this class in the SAM model predicts a mask conditioned on user-provided prompts. $SAMPredictor()$ first embeds the image for once, and then iteratively looks for patterns based on the input prompts. In our case, the prompts to $SAMPredictor()$ are basically the standalone GDSII-derived masks. This seems like a plausible solution, but $SAMPredictor()$ tends to fall back in the same local pixel neighborhood, which is visible in Figure~\ref{fig:sam_maskprompt} as multiple boxes overlapping on the same segment. Thus, we propose WALDO, where we leverage the class-agnostic module of SAM, which blindly segments the image and proposes a set of segments, which is rectified by our $SegmentRectifier()$. 

We evaluate cell localization against manually annotated IHP-130nm cell boxes, matching predictions one-to-one at IoU $\geq$ 0.5 and treating fillers as ignore regions. SegmentRectifier's nine thresholds were selected on a tuning split and evaluated once on held-out images.

\begin{figure}[h]
    \centering
    \begin{subfigure}{0.32\textwidth}
        \includegraphics[width=\linewidth]{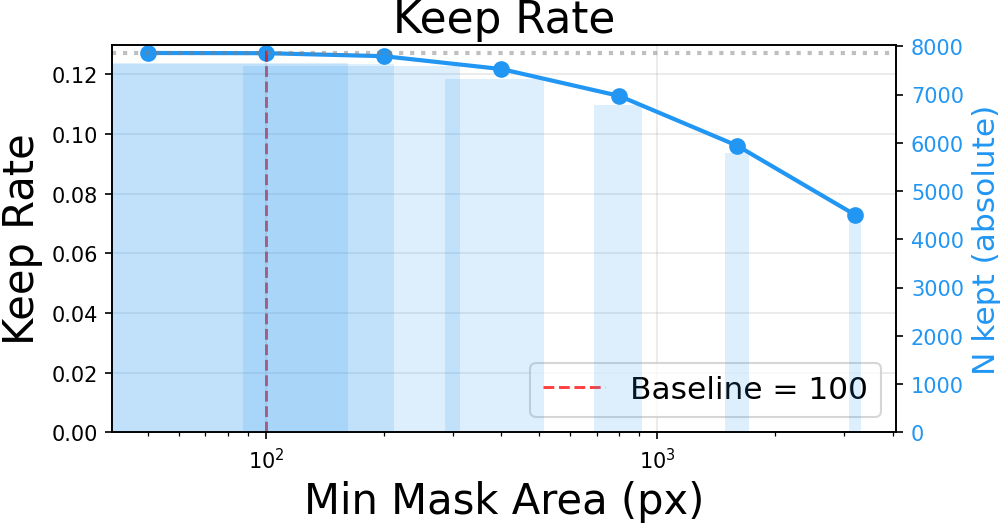}
        \caption{ }
        \label{fig:min_mask_area_kp}
    \end{subfigure}
    \begin{subfigure}{0.32\textwidth}
        \includegraphics[width=\textwidth]{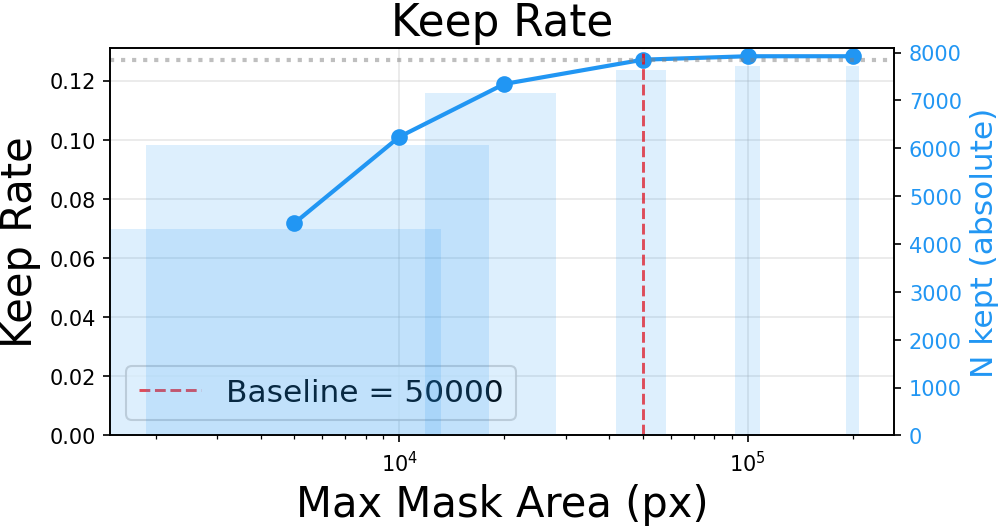}
        \caption{}
        \label{fig:max_mask_area_kp}
    \end{subfigure}
    \begin{subfigure}{0.32\textwidth}
        \includegraphics[width=\textwidth]{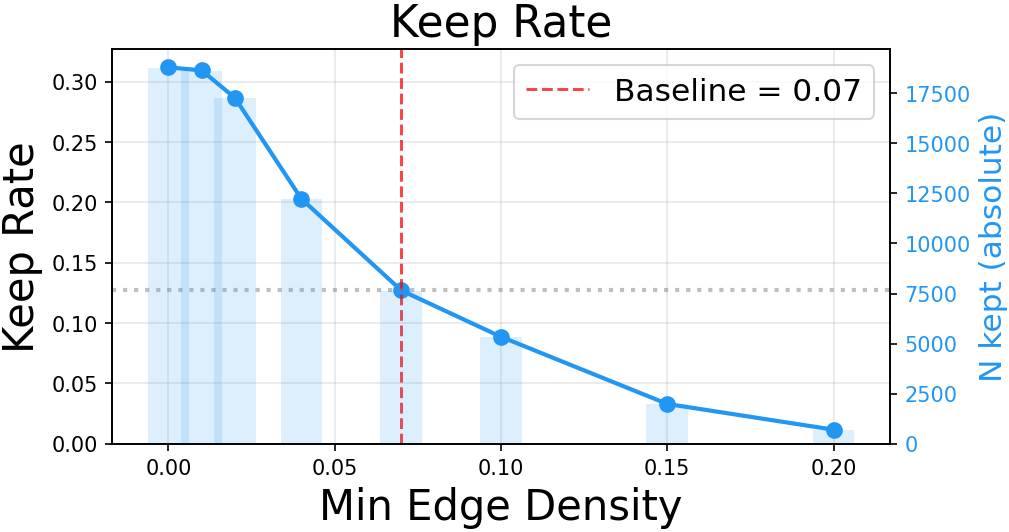}
        \caption{}
        \label{fig:min_edge_density_kp}
    \end{subfigure}
    \begin{subfigure}{0.32\textwidth}
        \includegraphics[width=\textwidth]{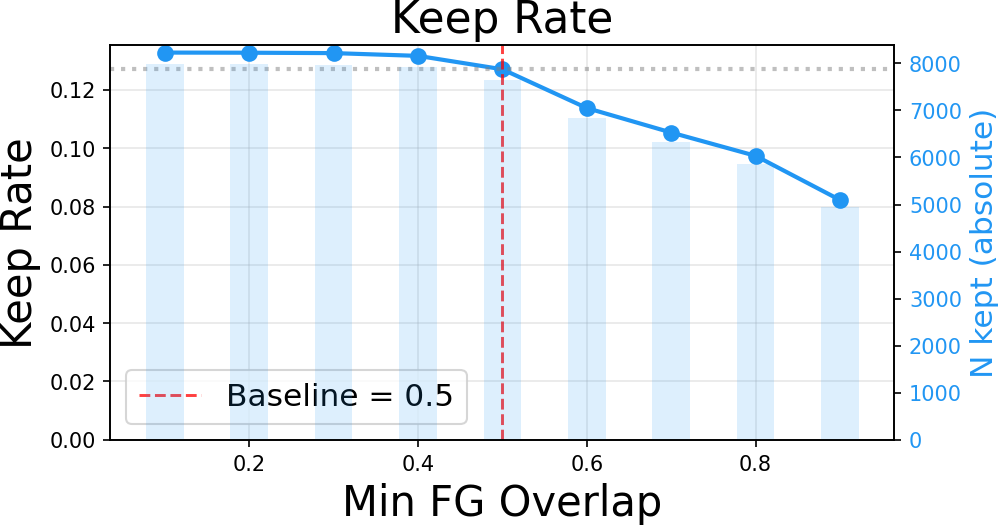}
        \caption{ }
        \label{fig:min_fg_overlap_kp}
    \end{subfigure}
    \begin{subfigure}{0.32\textwidth}
        \includegraphics[width=\linewidth]{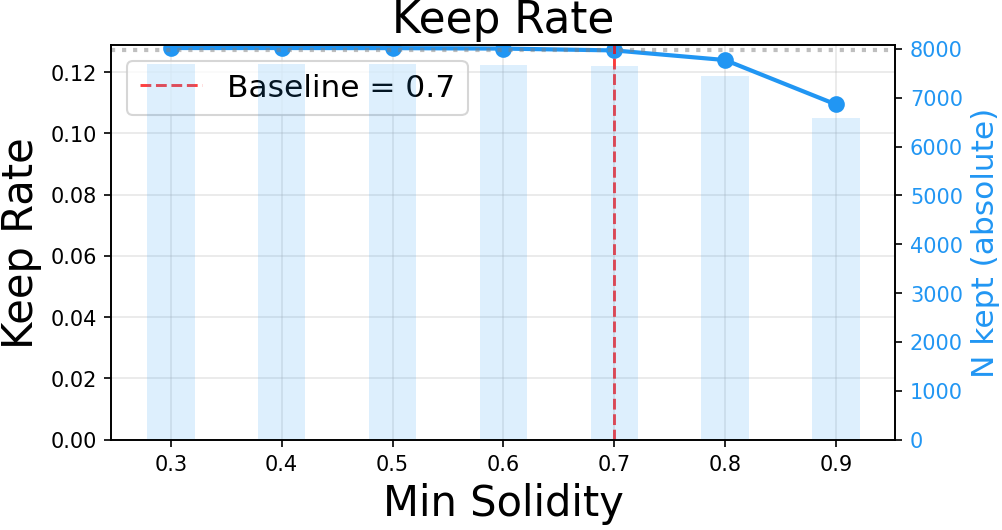}
        \caption{ }
        \label{fig:min_solidity_kp}
    \end{subfigure}
    \begin{subfigure}{0.32\textwidth}
        \includegraphics[width=\textwidth]{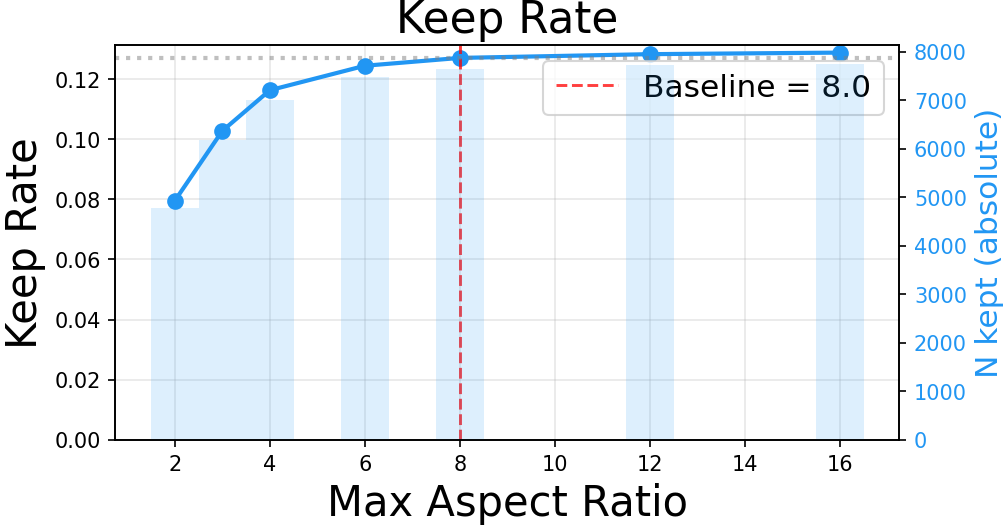}
        \caption{}
        \label{fig:max_aspect_ratio_kp}
    \end{subfigure}
    \begin{subfigure}{0.32\textwidth}
        \includegraphics[width=\textwidth]{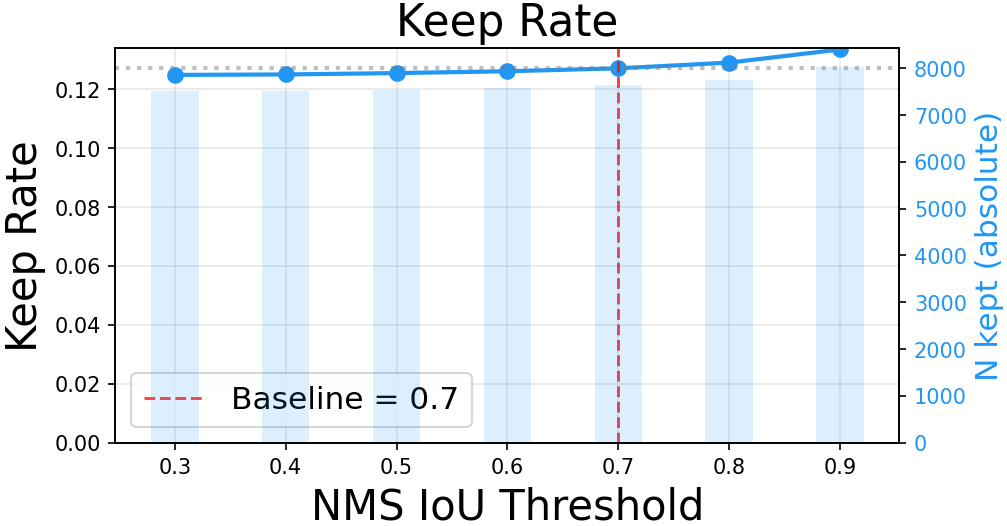}
        \caption{}
        \label{fig:nms_iou_thresh_kp}
    \end{subfigure}
    \begin{subfigure}{0.32\textwidth}
        \includegraphics[width=\textwidth]{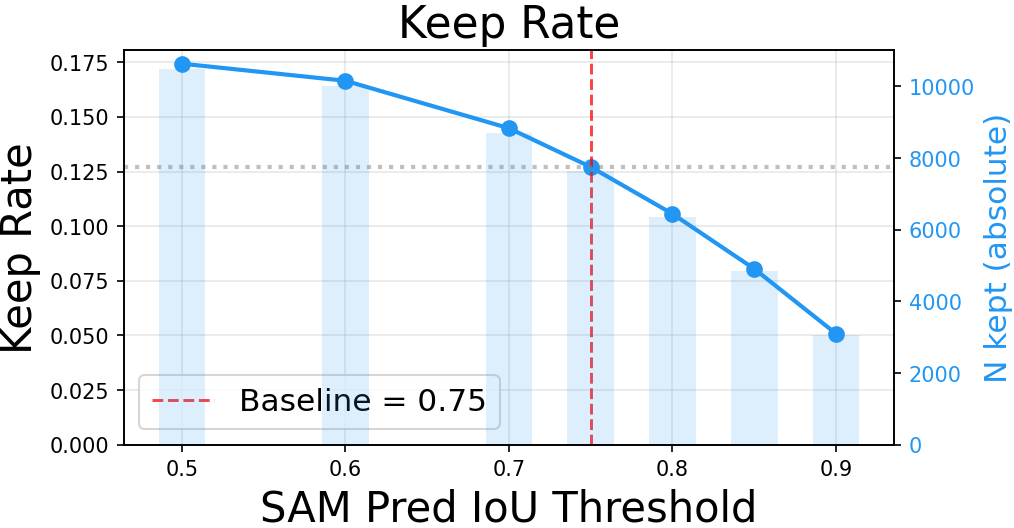}
        \caption{ }
        \label{fig:sam_pred_iou_kp}
    \end{subfigure}
    \begin{subfigure}{0.32\textwidth}
        \includegraphics[width=\textwidth]{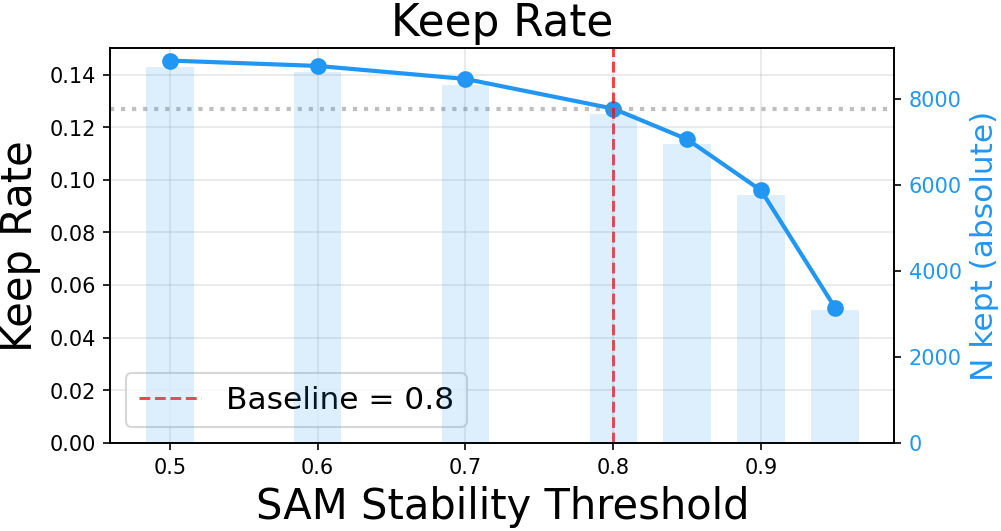}
        \caption{ }
        \label{fig:sam_stability_kp}
    \end{subfigure}
    \caption{The variation of keep rate ($k_r$) across all the nine hyperparameters of $SegmentRectifier()$. We decide the hyperparameter values based on the value of $k_r$.}
    \label{fig:keeprate}
\end{figure}

\subsubsection{Ablation Study of Hyperparameters for $SegmentRectifier()$}   \label{ablation}


In this phase, we perform an ablation study to understand the effect of each parameter on the rectification of the raw segment set proposed by SAM. Figure~\ref{fig:only_sam_last10} showcases a subset of the raw segment set.  We acquire a total raw segment population of $60,138$ segments across $54$ SEM images. For each hyperparameter, we iterate through a set of values to understand the performance curves. Figure~\ref{fig:keeprate} portrays the different operating points for the $9$ hyperparameters, along with our baseline value marked with red. The baseline configuration yields $7,643$ rectified segments. We consider a Keep Rate ($k_r$) of the segments calculated as 
\begin{equation}   \label{eqn:kr}
    k_r = \frac{\#segments\ kept\ after\ applying\ hyperparameters}{Total\ raw\ segments} 
\end{equation} to account for the change in each hyperparameter and the mean SAM confidence. The variation of $k_r$ with the hyperparameters is portrayed in Figure~\ref{fig:keeprate}. The following inference is drawn based on the operating point variation of the hyperparameters.

\begin{table}[t]
\centering
\caption{Classification and localization performance of ConvNeXt-Base
for IHP-130nm standard cells. Classification is performed without
manually labelled training data.}
\label{tab:convnext_classification_localization}
\begin{tabular}{llc}
\toprule
\textbf{Task} & \textbf{Evaluation Metric} & \textbf{Result} \\
\midrule

\multicolumn{3}{l}{\textbf{Localized-Cell Classification}} \\
\midrule
& Top-1 Accuracy & 80.0\% \\
& 95\% Confidence Interval & 75.2\%--83.7\% \\
& Balanced Accuracy & 80.1\% \\
& Macro-F1 Score & 0.802 \\
& Validation Accuracy & 82.8\% \\
& Validation Macro-F1 Score & 0.830 \\
& Synthetic Template Accuracy & 87.0\% \\

\midrule
\multicolumn{3}{l}{\textbf{Cell Localization (IHP-130nm Ground-Truth Boxes)}} \\
\midrule
& Average Precision at IoU $=0.50$ (AP50) & 0.839 \\
& Test Recall & 0.953 \\
& Test Precision & 0.687 \\
& Test F1 Score & 0.798 \\
& Mean Intersection over Union (IoU) & 0.813 \\

\bottomrule
\end{tabular}
\end{table}

\begin{itemize}[leftmargin=*]
    \item $A_{min}$ (Baseline: 100 px):
Reducing $A_{min}$ from 100 (7,643 segments) to 50 (7,647 segments) recovers only 4 additional segments. The filter is essentially inactive below 100 px. This suggests that tiny segments do carry lower SAM confidence. Thus, $A_{min}$ is already at the optimal value.
    \item $A_{max}$ (Baseline: 50,000 px):
At 100,000 and 200,000 px, the results are identical (7,713), which means there are no segments in the raw cache with area between that range. Tightening to 20,000 px loses 494 segments but raises mean FG overlap (0.8955), suggesting that large segments frequently span both foreground particles and background.
Thus, $A_{max}$ can be further tightened to 20,000 px.
    \item $\tau_{edge}$ (Baseline: 0.07):
At 0.0 (no filtering), 18,764 segments pass all other gates, that a $k_r$ of 31.2\%. 
The baseline at 0.07 cuts this to 7,643 (12.7\%), meaning edge density alone eliminates 11,121 segments, representing 59\% of what all other gates would have passed.
This means high edge density segments are less aligned with the binarised foreground, because they are picking up internal particle texture rather than particle boundaries.
Most of the filtering action happens between 0.04 and 0.07.
Thus, $\tau_{edge}$ is already optimal at 0.07. 
    \item $\tau_{fg}$ (Baseline: 0.50):
From 0.10 to 0.40, the filter is almost completely inert.
At 0.50 (baseline), it starts engaging, with 277 segments removed, relative to 0.40.
From 0.60 onward, the filter becomes increasingly aggressive.
A mask with 0.95 $\tau_{fg}$ sits almost entirely inside a bright region. A mask with 0.40 $\tau_{fg}$ spans the particle-substrate boundary.
However, higher $\tau_{fg}$ reduces SAM confidence.
Thus, $\tau_{fg}$ is already optimal at 0.50. 
    \item $\tau_{sol}$ (Baseline: 0.70):
From 0.30 to 0.70, the number of kept segments changes by only 47 (7,690 to 7,643).
This means, essentially, all segments SAM generates on these SEM images are already highly solid or convex shapes.
    \item $r_{max}$ (Baseline: 8.0):
From 8.0 to 16.0, the gain is only 106 segments, thus the filter is already at near-saturation.
Mean SAM confidence rises as the ratio tightens (0.8763 at 2.0 vs 0.8715 at 16.0), confirming that elongated/irregular segments are rated less confidently by SAM.
    \item $NMS$ (Baseline: 0.70):
Across the entire sweep from 0.30 to 0.90, total kept segments range from 7,509 to 8,028.
The very small effect of NMS across all thresholds indicates that segments in this dataset have low mutual overlap after all other gates are applied.
    \item $\tau_{iou}$ (Baseline: 0.75):
Lowering this parameter to 0.50 admits 10,485 segments (keep rate 17.4\%) with mean SAM confidence crashing to 0.8160, while raising it to 0.85 cuts to 4,840 segments (8.0\%) with mean confidence rising to 0.9117, and raising it to 0.90 yields only 3,056 segments (5.1\%) at 0.9327 confidence. Thus, this parameter is also at the optimal value.
    \item $\tau_{stab}$ (Baseline: 0.80):
At 0.50-0.70 (below baseline), $k_r$ drops from 14.5\% to 13.8\% with deteriorating confidence. At 0.85, $k_r$ drops to 11.5\% with confidence rising to 0.8770. At 0.90, $k_r$ is 9.6\% with confidence 0.8880.
Thus, the baseline at 0.80 is well-placed, it is in a region where stability is genuinely discriminating SAM outputs.
\end{itemize}
Hence, we modify our baseline configuration according to the aforementioned inference, which finally retains $5,160$ segments ($8.58\%$) with a mean SAM confidence of $0.8718$. We achieve a macro predicted IoU of $0.923$ and macro stability of $0.959$ with this approach. This further validates the outstanding performance of our proposed tool in localizing standard cells from noisy SEM images. SegmentRectifier costs 0.31 s per tile, 1.7\% of total runtime, and scales linearly with tile area.
Given the premise of weak supervision, cell types are predicted by a ConvNeXt-base classifier trained only on PDK templates and unlabeled SEM crops, while manual labels are used for evaluation only. Despite a considerable domain shift between SEM images and the template query bank, our classifier achieves $80\%$ classification accuracy for unlabeled segmented standard cells, with ConvNeXt-base significantly outperforming ConvNeXt-tiny. The localization and classification results are summarized in Table~\ref{tab:convnext_classification_localization}.

\section{Conclusion}
\label{sec:conclusion}

In this work, we address the growing challenge of performing hardware reverse engineering (HRE) on fabricated ICs when the target-chip GDSII and manually annotated SEM data are unavailable. We present CLUE \textit{for} WALDO, an end-to-end pipeline for inferring the underlying standard-cell organization directly from noisy SEM imagery while leveraging only the available PDK and standard-cell library information. By combining global structural inference with local instance-level segmentation and classification, the proposed methodology avoids the dependence on a golden GDSII representation of the target IC while systematically recovering its standard-cell distribution.
At the global level, we identify the periodic organization of standard cell rows through layer-agnostic power rail and structural cues. By exploiting the recurring spatial characteristics of the fabricated cell array rather than relying on a specific physical primitive, our tool anchors on a consistent row-level reference for subsequent analysis. This structural decomposition reduces the search space for cell localization, improving the isolation of individual standard cell instances. At the local level, we leverage zero-shot, class-agnostic segmentation together with geometry-aware mask refinement for identifying candidate standard cell instances, followed by PDK-guided classification for recovering the corresponding cell identities. The resulting framework therefore transforms noisy SEM observations into a structured standard cell map and corresponding GDSII-equivalent representations.
We experimentally validate the proposed methodology using SEM images obtained from three fabricated ICs designed using the \textbf{IHP 130\,nm} and \textbf{SkyWater 130\,nm} open-source PDKs. In addition, we evaluate the generalizability of the proposed power-rail segmentation and standard cell localization mechanisms across SEM images originating from \textbf{28\,nm}, \textbf{40\,nm}, \textbf{65\,nm}, and \textbf{90\,nm} process technologies. These evaluations demonstrate that the underlying periodic organization exploited by our tool can be utilized across substantially different imaging conditions and technology nodes, while the subsequent standard cell localization and classification enable the recovery of individual standard cell instances without requiring manually annotated SEM training data.

By establishing a global-to-local inference framework, we demonstrate that fabricated ICs can be structurally interpreted from SEM imagery even in the absence of a golden circuit representation. The resulting standard cell map further provides a foundation for reconstructing higher-level circuit structure, validating fabricated designs, identifying structural deviations, and investigating potential hardware-security threats such as tampering, counterfeit modifications, IP piracy, and Trojan-induced alterations. Consequently, we position CLUE for WALDO as a scalable foundation for automated post-silicon hardware assurance, while also highlighting the continuing need for robust HRE countermeasures as imaging-driven reconstruction capabilities are advancing.

\subsection{Ethical Roadmap of Hardware Reverse Engineering}
\label{subsec:discussion}


\textcolor{black}{Hardware reverse engineering (HRE) is inherently dual-use. The same
capabilities that enable the recovery and analysis of fabricated circuits
can also be used for legitimate hardware assurance, counterfeit detection,
supply-chain verification, and hardware-Trojan investigation, while
potentially enabling IP extraction or unauthorized
replication when used against third-party devices. This duality is
particularly relevant to the proposed framework because the ability to
recover a standard cell map from SEM imagery can support both defensive
post-silicon verification and offensive reverse engineering.
We therefore distinguish between \emph{reproducibility artifacts} and
\emph{operational reverse-engineering artifacts}. The former are released
to enable independent validation of the scientific claims, whereas the
latter are restricted because their unrestricted release could materially
lower the barrier to unauthorized extraction of proprietary designs.
Specifically, we plan to release the following artifacts:\circled{1} Source code for the proposed algorithms, \circled{2} SegmentRectifier implementation, \circled{3} Training and evaluation code, and \circled{4} Reproducibility metadata.
In contrast, the following artifacts will not be released publicly: \circled{1}Golden GDSII and netlists of proprietary target ICs, \circled{2} Proprietary PDKs and standard cell libraries, and \circled{3} Sensitive SEM datasets.}

\subsection{Future Scope}   \label{subsec:futurescope}
This is the first work to successfully infer \textcolor{black}{standard cell map directly from noisy SEM images by localizing and identifying the power rails and the corresponding standard cells nested within the power rail row strips.} This opens new directions for both hardware security assessment and defense design. This work further paves the way for solving many open challenges in this domain, \textcolor{black}{including but not limited to full netlist recovery and logic inference, especially when clean annotated datasets are not available. We pose full circuit reconstruction as a future endeavour, as the current framework primarily recovers standard cell instances and their spatial organization, rather than the complete inter-cell connectivity. Inferring the underlying circuit requires reliably recovering inter-cell metal routing, vias, higher metal layers, and net identities from SEM imagery, where structures can overlap, become occluded, or exhibit process-induced variations. Furthermore, establishing connectivity across multiple imaging layers requires accurate layer registration and alignment. Consequently, translating the recovered standard cell map into a complete gate-level netlist currently requires additional multi-layer image interpretation and connectivity reconstruction, which we reserve for future work. } The most pressing concern in this regard is the inclusion of hardware Trojans in the IC layouts either by an inside-foundry adversary or an outsider. 
\cite{trojan_insertion_vs_layout_defenses} proposes an ensemble of fabrication-time Trojan insertion methods and their probable layout-level defenses. However, they propose pre-silicon defense against Trojans. We intend to enhance our frameworks to extend the state-of-the-art pre-silicon defense techniques to post-silicon defense techniques, while also exploring current vulnerabilities in the IC fabrication flow.

\bibliographystyle{alpha}
\bibliography{references}

\end{document}